\documentclass[10pt]{article}
\usepackage{pajo_preprint}

\usepackage[numbers,sort&compress]{natbib}
\usepackage{amsmath,amssymb,amsthm}
\usepackage{bm}
\usepackage{booktabs}
\usepackage{array}
\usepackage{graphicx}
\usepackage{adjustbox}
\usepackage{xcolor}
\usepackage{xspace}
\usepackage{enumitem}
\usepackage[font=small]{caption}
\usepackage[hidelinks]{hyperref}
\usepackage{algorithm}
\usepackage{algorithmic}

\setlist{leftmargin=2em,topsep=2pt,itemsep=3pt,parsep=2pt}
\theoremstyle{definition}
\newtheorem{rmk}{Remark}

\newcommand{\ours}{PA-JO\xspace}
\newcommand{\oursinit}{PA-Init\xspace}
\newcommand{\E}{\mathbb{E}}
\newcommand{\Var}{\mathbb{V}}
\DeclareMathOperator{\Cov}{Cov}
\DeclareMathOperator*{\argmax}{arg\,max}

\hypersetup{
  pdftitle={Reducing the expected cost of robot morphology-control co-design via progress-aware joint optimization},
  pdfauthor={Woohyun Byun, Sungwon Lim, Woochul Nam}
}

\title{Reducing the expected cost of robot \\ morphology–control co-design via \\ progress-aware joint optimization}

\author{Woohyun Byun \\
  \mdseries Department of Mechanical Engineering \\
  \mdseries Chung-Ang University \\
  \mdseries Seoul, Republic of Korea \\
  \mdseries \texttt{imbwh@cau.ac.kr}
\And
Sungwon Lim \\
  \mdseries Department of Mechanical Engineering \\
  \mdseries Chung-Ang University \\
  \mdseries Seoul, Republic of Korea \\
  \mdseries \texttt{tjd028@cau.ac.kr}
\AND
Woochul Nam\thanks{Corresponding author.} \\
  \mdseries Department of Mechanical Engineering \\
  \mdseries Chung-Ang University \\
  \mdseries Seoul, Republic of Korea \\
  \mdseries \texttt{wcnam@cau.ac.kr}}

\begin{document}

\maketitle

\begin{abstract}
Sharing a single morphology-conditioned policy across candidate morphologies eliminates the nested policy training required by deep reinforcement learning-based co-design, thereby reducing the cost per run. The saving has a price: a morphology is no longer ranked by the return of its best policy but by that of the current shared policy, a surrogate. Outcomes vary across random seeds, so runs are repeated until one reaches a required level. The practical cost is therefore the budget of one run multiplied by the expected number of runs, yet prior work has mainly reduced the former and has not counted the latter. This study compares methods by this expected cost and examines what drives each factor in a representative joint method, Base-JO. First, morphology parameters given to the policy in physical units are barely used, and the policy learns one behavior for all morphologies; input normalization restores morphology-specific adaptation, and together with larger learning rates for the morphology distribution they cut the cost of reaching the original performance level to one-twentieth. Second, for the score-function update, only the non-uniform part of the surrogate gap, which arises when policy progress differs across morphologies, distorts the morphology update. Progress-aware joint optimization (PA-JO) mitigates this distortion by revising initialization, sampling, policy sharing, and the update rule. Because co-design seeks the best outcome, demanding targets matter: in Walker2d, all five PA-JO runs reached 75\% of the best-known return, which at most two of five runs of any baseline reached. Ablations showed the signature of each targeted distortion.
\end{abstract}

\section{Introduction}\label{sec:intro}

The performance of a robot depends on the interaction between its morphology and its control~\citep{pfeifer2006body,paul2006morphological}. Sequential design, which fixes the morphology before the controller is designed, cannot exploit this interaction~\citep{park1994concurrent,fathy2001coupling}. Co-design instead treats morphology and control as a single optimization problem. It originated in evolutionary robotics~\citep{sims1994evolving,lipson2000automatic,cheney2014unshackling} and, with the emergence of embodied intelligence and learned control~\citep{liu2025embodied,lu2025bodygen}, is now applied to platforms ranging from soft crawlers to humanoid robots~\citep{chen2026pretraining,schneider2025task,schaff2023sim,liu2025embracing}.

Deep reinforcement learning (DRL) has extended co-design to robots whose dynamics are difficult to model analytically, because the controller for each candidate morphology can be learned in simulation~\citep{chen2020hardware,cheng2024structural,schneider2025task,chen2026pretraining}. It has also made each candidate expensive to evaluate. The value $F(m)$ of a morphology $m$ is the return achieved by its optimal policy, and estimating it requires, in principle, training a policy from scratch for that morphology~\citep{schaff2019jointly,ha2019reinforcement,luck2020data}.

Existing methods reduce this computational cost through two approaches, distinguished by whether a policy is trained separately for each candidate morphology. Bilevel methods nest the two optimizations: an outer loop proposes candidate morphologies and an inner loop trains a policy for each, often reusing data or networks across candidates~\citep{gupta2021embodied,luck2020data,belmonte2022meta,chen2023c,hernandez2025co,chen2026pretraining}. Joint methods remove this nesting by updating the morphology and the policy on the same time scale, typically with a single morphology-conditioned policy shared across all morphologies~\citep{ha2019reinforcement,schaff2019jointly,jackson2021orchid}.

The representative joint method of this kind is that of \citet{schaff2019jointly}, referred to here as Base-JO. It places a distribution over morphologies, a Gaussian mixture model (GMM) whose components share a single morphology-conditioned policy, and shifts this distribution toward higher-return morphologies with the score-function estimator of REINFORCE~\citep{williams1992simple}. The update needs only the returns of sampled morphologies and therefore works with any simulator. The scheme has since been extended to combinatorial limb morphologies~\citep{schaff2022nlimb} and transferred from simulation to physical soft robots~\citep{schaff2023sim}.

\begin{figure}[t]
\centering
\includegraphics[width=\textwidth]{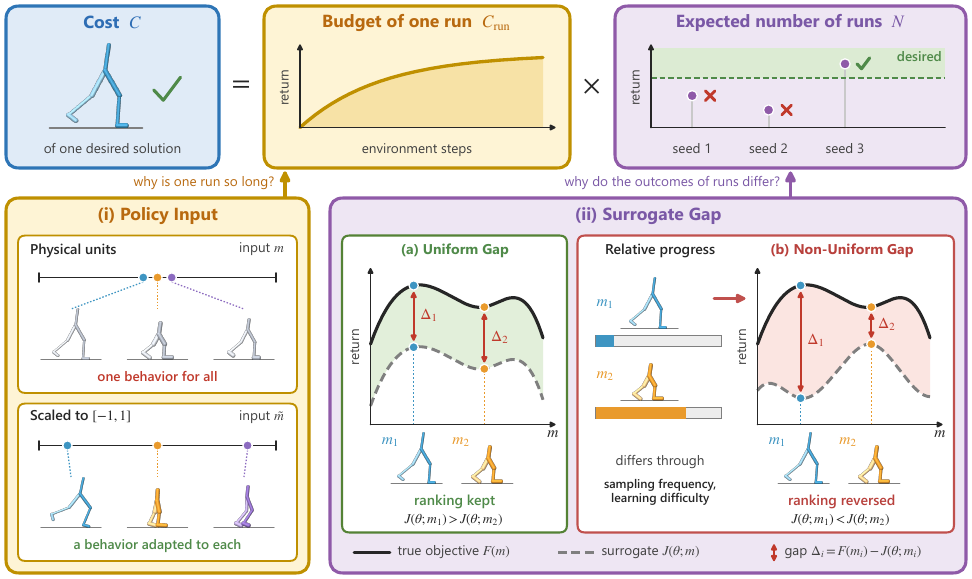}
\caption{Schematic of the cost of a desired solution and what drives its two factors. Top: the cost $C$ is the budget of one run multiplied by the expected number of runs until one reaches the required level. (i) Given morphology parameters in physical units, the policy hardly distinguishes morphologies and learns one behavior for all; scaled parameters let it adapt to each. (ii) The surrogate gap $\Delta_i=F(m_i)-J(\theta;m_i)$. (a) A uniform gap leaves the ranking of morphologies unchanged. (b) When the relative progress of the policy differs across morphologies, the gap becomes non-uniform and can reverse the ranking: $m_1$ is better under $F$, but $m_2$ appears better under $J(\theta;\cdot)$. }
\label{fig:cost_overview}
\end{figure}

How far can the outcome of a co-design run be relied on? The outcome of a run varies with the random seed. Co-design remains an optimization, so the solution sought is the one of highest performance, and a run that yields less has not found it. A solution is therefore called desired here when its performance reaches a required level, and the number of runs needed until one measures how sensitive a method is to the seed. The practical cost of co-design is then the cost of one desired solution, $C=C_{\mathrm{run}}\times N$: the budget of one run multiplied by the expected number of runs until one returns a desired solution (Fig.~\ref{fig:cost_overview}). Research on DRL-based co-design has mostly aimed at the first factor. To the best of our knowledge, the second has not been counted as part of the cost in this field, although the two multiply.

This study builds on Base-JO and aims to reduce both factors, and thereby $C$. Base-JO is costly in the first: a run was trained for 1B environment steps~\citep{schaff2019jointly,schaff2022nlimb,schaff2023sim}. Two questions guide the study. (i) Why does one run of Base-JO need such a large budget? (ii) What must change for the expected number of runs to fall as well?

The answer to the first question lies in the policy input. Base-JO appends the morphology parameters to the state in physical units, where they occupy narrow intervals and vary little next to the state variables, so the policy hardly distinguishes one morphology from another. In effect, the policy is trained as under domain randomization~\citep{tobin2017domain}: it learns a single behavior that is robust across the sampled morphologies instead of a behavior adapted to each. Scaling each parameter to $[-1,1]$ and normalizing the state lets the policy adapt to individual morphologies, and policy adaptation can then keep pace with a faster-moving morphology distribution. In Walker2d, Base-JO with this input and larger learning rates for the morphology distribution exceeded, in four of five runs of 100M steps, the mean return that it reached with its original settings in 1B steps.

The second question requires an account of why runs differ. Joint methods avoid the cost of training a policy for each candidate by removing the nesting, but this saving puts the second factor at risk. Without a policy trained for it, a morphology is ranked by the surrogate objective $J(\theta;m)$, the return of the current policy $\pi_\theta$ on morphology $m$, in place of the true objective $F(m)$. The difference $F(m)-J(\theta;m)$ is referred to as the surrogate gap. A gap that is uniform across morphologies, whatever its magnitude, lowers all returns by the same amount and leaves their ranking and the morphology update unchanged (Fig.~\ref{fig:cost_overview}(a)). Only the variation of the gap across morphologies, its non-uniform part, affects the expected update and its variance, and it can reverse the ranking (Fig.~\ref{fig:cost_overview}(b)).

The gap becomes non-uniform when the relative progress of the shared policy, defined as the fraction of its initial gap that the policy has closed, differs across morphologies. A return then reflects both the value of a morphology and the extent to which the policy has adapted to it. Two factors make the relative progress differ: sampling frequency (how often a morphology and its neighbors are sampled) and learning difficulty (how difficult it is for the policy to improve on a given morphology). Differences in the rate of controller adaptation are likewise known to bias evolutionary co-design~\citep{cheney2018scalable,gupta2021embodied}. The search is thereby steered toward morphologies that are favored by adaptation and not by value. Which morphologies the policy adapts to first can depend on the random seed, so some runs return poor solutions, which lowers the share of runs that reach the required level and raises the expected number of runs.

The non-uniformity cannot be eliminated, because a uniform gap would require $F$ for each morphology and thus the cost of bilevel methods. The answer to the second question is therefore to reduce it: progress-aware joint optimization (\ours{}) keeps the joint structure of Base-JO and the input form above, and revises the design choices at which differences in relative progress arise or act on the morphology update. At the initialization, the return of the warm-up policy is itself a surrogate objective, in which the value of a morphology is mixed with how easily the policy controls it. Progress-aware initialization (\oursinit{}) therefore starts the search in a region of high value, indicated by forward speed instead of return, and the frequent sampling of this region can supply the adaptation that its harder morphologies still lack. At the boundary of the morphology space, clipping maps all out-of-bounds samples onto the boundary, so boundary morphologies are sampled more often and the policy progresses further on them than on interior ones; a tanh-squashed Gaussian (TsG) keeps all samples inside the space and removes this difference in sampling frequency. Between mixture components, the shared policy adapts to some components first and can draw the updates of the others toward them; a component-wise policy (CwP) gives each component its own policy, and slow weight reallocation removes a component only after a sustained deficit in return. Within a Gaussian component, tail samples are rare, so the policy adapts to them late, yet they carry the largest scores; a rank-based update with mirrored sampling limits the influence of any single return.

The contributions are as follows.
\begin{itemize}
\item \emph{Cost of co-design.} DRL-based co-design methods are compared by the expected cost of a desired solution, at a reference target, the mean return of Base-JO with its original budget, and at demanding targets set at fractions of the best-known return. In Walker2d, all five runs of \ours reached 75\% of the best-known return, against at most two of five runs of any other method. From this level upward, \ours was the cheapest method in wall-clock time; in environment steps, accelerated bilevel methods cost less at the targets that they reached.

\item \emph{Policy input.} A shared policy that receives the morphology parameters in physical units is shown to make little use of them. With input normalization and larger learning rates for the morphology distribution, Base-JO reached the reference target at one twentieth of its original expected cost.

\item \emph{Ease--value view.} For a shared policy, how easily a morphology is controlled is distinguished from its value. In Walker2d, the warm-up return ranked morphologies primarily by survival: value was correlated with forward speed, whereas no correlation with the warm-up return was resolved, and the two morphologies of highest value were ones on which the warm-up policy fell.

\item \emph{Non-uniform surrogate gap.} Only the non-uniform part of the surrogate gap is shown to distort the morphology update, and it is related to differences in relative progress across morphologies. Against Base-JO with the same input and learning rates, \ours raised the number of runs that reached 75\% of the best-known return from two to five, and an ablation that removes one prescription at a time found the signature of the distortion that each targets.
\end{itemize}

\section{Related work}\label{sec:related}

Three lines of work are relevant to the present problem: co-design methods, which differ in how candidate morphologies are evaluated and in how they reduce the cost of one run; measures of cost that account for the variability between runs; and shared policies, whose performance replaces the value of a morphology in joint methods.

\subsection{Co-design methods and the cost of one run}\label{ssec:rw-codesign}

\paragraph{Bilevel methods.}
Bilevel methods evaluate each candidate morphology with a policy trained for that morphology. The comparison of candidates therefore approximates the true objective $F$, but the inner training makes every evaluation expensive. In the basic form, a policy is trained for each candidate proposed by an outer search, such as evolution~\citep{gupta2021embodied,cheng2024structural} or Bayesian optimization~\citep{schneider2025task}. Two strategies reduce this cost, and a method may combine them; methods that adopt either strategy are referred to here as accelerated bilevel methods.

The first strategy shortens the policy training for each morphology. The policy is initialized from one learned on other morphologies, by meta-learning~\citep{belmonte2022meta}, by pretraining~\citep{chen2026pretraining}, or by transfer through a graph neural network~\citep{wang2019neural}, or its training is cut short, by early termination of poorly performing candidates~\citep{schneider2025task} or by evaluation after fewer training epochs~\citep{hu2021neural}.

The second strategy reduces the number of morphologies for which a policy is trained, by reusing the data of previously evaluated morphologies to estimate the performance of new candidates. Coadapt obtains this estimate from a critic trained on the data of all previous morphologies, and also initializes the policy for each morphology from a policy trained on the same data~\citep{luck2020data}. CoSIL adds state-aligned self-imitation to Coadapt, which improves data efficiency and the recovery of behavior after a change of morphology~\citep{hernandez2025co}. Other methods guide the search with a network trained on the data of all morphologies by offline reinforcement learning~\citep{chen2023c}, or with a comparator that predicts which of two morphologies is better~\citep{jiang2023surrogate}.

Both strategies reduce the cost at the expense of the accuracy with which $F$ is estimated: shortened training tends to underestimate the value of a morphology, and a critic or a comparator is itself a surrogate of the value. These methods nevertheless retain the nested structure, in which a policy is trained for each evaluated morphology.

\paragraph{Joint methods.}
Joint methods take this exchange of accuracy for cost furthest. They remove the inner training: the morphology and the policy are updated on the same time scale, so no policy is trained to convergence for a candidate morphology, and the surrogate objective $J(\theta;m)$ of the current policy replaces $F(m)$ in the morphology update (Section~\ref{ssec:pf-joint}). Most joint methods share one policy across morphologies. Direct methods differentiate $J$ with respect to the morphology parameters and therefore require a differentiable simulator or hardware model, either given or learned~\citep{jackson2021orchid,chen2020hardware,he2024morph}.

Indirect methods require only the episode returns of the current policy. \citet{ha2019reinforcement} treats the body parameters and the policy weights as a single vector and updates both with a population-based policy gradient. Base-JO~\citep{schaff2019jointly} maintains a distribution over morphologies, conditions the controller on the morphology parameters, and shifts the distribution toward higher-performing morphologies. This scheme was extended to combinatorial limb morphologies with a universal morphology-conditioned policy~\citep{schaff2022nlimb} and transferred from simulation to physical soft crawlers~\citep{schaff2023sim}. Transform2Act incorporates the morphology decisions into the policy, which first transforms the agent and then controls it, and trains both stages with policy gradients~\citep{yuan2022transform2act}.

All of these methods reduce the cost of one run: they train fewer policies, train them for less time, or train none to convergence. How often a run must be repeated before it returns a desired solution is not part of the cost that they reduce; Section~\ref{ssec:rw-cost} turns to measures that include it. The accuracy given up in exchange for the lower cost is the subject of Section~\ref{ssec:rw-policy}.

\subsection{Run-to-run variability and the cost of a solution}\label{ssec:rw-cost}

The outcome of a DRL run varies with the random seed, even under identical hyperparameters~\citep{henderson2018deep}. Because runs can be computationally expensive, the number of seeds evaluated is often limited, leaving estimates of expected performance uncertain~\citep{colas2018how,agarwal2021deep}.
This literature regards the variability as statistical uncertainty in the comparison of algorithms and recommends more runs, interval estimates, and robust aggregates. The constraint is tighter in co-design, where a single run trains a policy over many morphologies and may consume 1B environment steps~\citep{schaff2019jointly}; results are accordingly reported over a few seeds, or for the best run. For a user who needs a desired solution, however, the variability is not only a matter of estimation: a run that falls short of the required level must be repeated, and each repetition incurs the cost of a run.

Research on stochastic search counts this repetition as running time. Restart strategies were analyzed for randomized algorithms whose running time is a random variable~\citep{luby1993optimal}, and running times have been characterized by their empirical distribution rather than by a mean alone~\citep{hoos1998evaluating}. In black-box optimization, an algorithm that reaches a target value in a single run with positive probability reaches it with probability one under independent restarts, and the expected running time of the restarted algorithm combines the length of a run with its probability of success~\citep{auger2005performance}. The COCO platform adopts this running time, evaluated over a range of target values, as its measure of performance~\citep{hansen2021coco}. The cost $C$ of Section~\ref{ssec:s-metrics} adapts it to runs of a fixed budget, in which success is determined from the returned pair after a run ends. To the best of our knowledge, DRL-based co-design methods have not been compared by such a measure.

\subsection{Shared policies as surrogate evaluators}\label{ssec:rw-policy}

\paragraph{Conditioning on the morphology.}
Architectures based on message passing~\citep{wang2018nervenet,huang2020one} or transformers~\citep{kurin2021my,gupta2022metamorph,pan2025morphology} allow one policy to control morphologies of different topologies. When morphologies differ only in continuous parameters, as in the present setting, the parameters can instead be appended to the input of a standard policy network. Policies conditioned in this way on dynamics parameters~\citep{yu2017preparing} or on a hardware encoding~\citep{chen2018hardware} outperformed unconditioned policies trained over the same variation, which correspond to domain randomization~\citep{tobin2017domain} and yield a single behavior that is robust across the sampled parameters. Appending the parameters does not ensure that the policy uses them, however: a policy was observed to ignore appended inputs that the task did not require~\citep{chen2018hardware}. Neither study treats the scale of the appended parameters as a condition of the method. Base-JO appends them in physical units~\citep{schaff2019jointly}; Section~\ref{ssec:r-input} shows that the policy then hardly distinguishes morphologies and that scaling restores its adaptation to each.

\paragraph{Bias in the comparison of morphologies.}
A controller that is still adapting does not perform equally well on all designs, and a comparison made with it inherits this disparity. In evolutionary co-design, a new morphology can be discarded before its controller has readapted~\citep{cheney2018scalable}, evolution selects morphologies that learn faster~\citep{gupta2021embodied}, and a population evaluated with a shared universal controller collapses toward designs that are easier to control~\citep{strgar2026accelerated}. In neural architecture search, shared weights degrade the ranking of candidate networks~\citep{yu2020evaluating}, and the evaluation is biased when candidates receive unequal opportunities of optimization~\citep{chu2021fairnas}. Selection thus depends on how far the controller has adapted to a design, and not only on the value of the design. The present study formulates this effect for the score-function update of indirect joint optimization, in which only the non-uniform part of the surrogate gap distorts the update (Section~\ref{sec:gap}). It attributes the non-uniformity to differences in relative progress, which arise from sampling frequency and from ease, that is, how easily the policy comes to control a morphology, and it separates ease from value by measurement.

Two kinds of remedy have been proposed. The first delays the judgment of a design until the controller has adapted to it: morphological innovation protection temporarily reduces the selection pressure on individuals whose morphology has just changed~\citep{cheney2018scalable}. The second divides the search space among several policies. Several shared networks, each covering one region, rank candidate architectures more accurately than a single one~\citep{zhao2021fewshot}; in co-design, policies are trained for fixed clusters of the morphology space~\citep{jeon2025convergent}, or for Gaussian regions that are refitted until they cover the space and then serve a separate optimizer as evaluators~\citep{sinha2026rapid}. \ours{} applies both within joint optimization. Slow weight reallocation removes a mixture component only after a sustained deficit in return, which serves the purpose of protection without a protection period. CwP assigns one policy to each mixture component; unlike the regions above, the components move toward morphologies of higher return, so their movement is the search itself and no separate optimizer is required.

\section{Preliminaries}\label{sec:prelim}

This section defines the co-design problem (Sections~\ref{ssec:pf-mdp} and~\ref{ssec:pf-codesign}) and introduces joint optimization and Base-JO, the method on which this study builds (Sections~\ref{ssec:pf-joint} and~\ref{ssec:pf-basejo}).

\subsection{Morphology-parameterized Markov decision process}\label{ssec:pf-mdp}

The robot topology (i.e., the numbers of links and joints) is fixed, and only continuous morphology parameters are optimized. Each parameter lies within a prescribed interval. The morphology space is thus a box, 
\begin{equation}
\mathcal{M}=\bigl\{m\in\mathbb{R}^{d_m} : c-l\le m\le c+l\bigr\},
\label{eq:pf-box}
\end{equation}
where $c$ and $l$ denote the vectors of interval midpoints and half-widths, respectively, and the inequalities are elementwise.

Each morphology $m\in\mathcal{M}$ defines a Markov decision process (MDP), and the family indexed by $m$ forms the morphology-parameterized MDP $\mathcal{T}_m=(\mathcal{S},\mathcal{A},\mathcal{P}_m,r,\gamma,\rho_{0,m})$, where $\mathcal{S}\subseteq\mathbb{R}^{d_s}$ and $\mathcal{A}\subseteq\mathbb{R}^{d_a}$ are the state and action spaces, $\mathcal{P}_m(s'\mid s,a)$ is the transition kernel, $r(s,a)$ is the reward, $\gamma\in[0,1)$ is the discount factor, and $\rho_{0,m}$ is the initial-state distribution. The morphology is fixed within an episode. An episode ends at the horizon $H$, or earlier when a termination condition such as a fall is met; this condition is part of $\mathcal{P}_m$ and is defined relative to the morphology (Section~\ref{ssec:s-env}). The fixed topology keeps $d_s$ and $d_a$ independent of $m$, and the reward has the same form for every morphology, so the morphology enters only through $\mathcal{P}_m$ and $\rho_{0,m}$.

A morphology-conditioned policy $\pi_\theta(a\mid s,m)$ maps a state and a morphology to a distribution over actions. One parameter vector $\theta$ thus defines a controller for every morphology in $\mathcal{M}$.

\subsection{Co-design problem}\label{ssec:pf-codesign}

Co-design seeks the morphology that performs best under its own best controller. The performance of the policy $\pi_\theta$ on a morphology $m$ is the expected episode return,
\begin{equation}
J(\theta;m)=\E_{\tau\sim\pi_\theta,\,\mathcal{T}_m}\Bigl[\textstyle\sum_{h=0}^{H_\tau-1}r(s_h,a_h)\Bigr],
\label{eq:pf-return}
\end{equation}
where $H_\tau\le H$ is the length of the episode $\tau$. Morphologies are compared by this undiscounted return; the discount factor $\gamma$ enters only the policy optimizer. The value of a morphology is the return of its best policy, $F(m)=\max_{\theta}J(\theta;m)$, and the co-design problem is the nested problem
\begin{equation}
m^*\in\argmax_{m\in\mathcal{M}}F(m),
\qquad
\theta^*\in\argmax_{\theta}J(\theta;m^*).
\label{eq:pf-nested}
\end{equation}
The nesting makes \eqref{eq:pf-nested} expensive: each evaluation of $F$ at a single morphology requires a full reinforcement learning run.

\subsection{Joint optimization}\label{ssec:pf-joint}

Joint methods update the morphology and the policy on the same time scale,
\begin{equation}
\max_{m\in\mathcal{M},\,\theta}J(\theta;m).
\label{eq:pf-joint}
\end{equation}
This problem has the same maximizers as \eqref{eq:pf-nested}, but every morphology update is computed under the current policy, which is in general not optimal for the morphologies being compared. The function $J(\theta;\cdot)$ thus serves as a surrogate objective for the true objective $F$, and the morphology update is accurate only to the extent that the two agree.

Direct methods differentiate $J(\theta;m)$ with respect to $m$, which requires a differentiable simulator~\citep{jackson2021orchid} or a differentiable hardware model~\citep{chen2020hardware}. Indirect methods place a morphology distribution $p_\phi$ over $\mathcal{M}$ and solve
\begin{equation}
\max_{\phi,\,\theta}\E_{m\sim p_\phi}\bigl[J(\theta;m)\bigr].
\label{eq:pf-indirect}
\end{equation}
They estimate the gradient with respect to $\phi$ from the returns of the episodes on which the policy is trained, and therefore place no requirement on the simulator. The score-function identity~\citep{williams1992simple} writes this gradient as an expectation under $p_\phi$,
\begin{equation}
\nabla_\phi\E_{m\sim p_\phi}\bigl[J(\theta;m)\bigr]=\E_{m\sim p_\phi}\bigl[s_\phi(m)\,J(\theta;m)\bigr],
\qquad
s_\phi(m):=\nabla_\phi\log p_\phi(m),
\label{eq:pf-score}
\end{equation}
where $s_\phi$ is the score. The expectation is estimated from $n$ morphologies $m_1,\dots,m_n$ drawn independently from $p_\phi$,
\begin{equation}
\hat{g}=\frac{1}{n}\sum_{i=1}^{n}s_\phi(m_i)\,\bigl(R_i-b\bigr),
\label{eq:pf-sf}
\end{equation}
where $R_i$ is the return of an episode run with $m_i$ and $\pi_\theta$, and $b$ is a baseline. A baseline that does not depend on the samples leaves the estimator unbiased, since $\E_{p_\phi}[s_\phi]=0$. The variance of the estimator is high, which slows the morphology search~\citep{schaff2019jointly,ha2019reinforcement}.

\subsection{Base-JO}\label{ssec:pf-basejo}

The indirect method studied here is Base-JO~\citep{schaff2019jointly}, which combines a GMM over morphologies with one morphology-conditioned policy shared by all mixture components. It is chosen because a GMM can represent modes in separate regions of $\mathcal{M}$, so that one run searches several regions, and because this combination has been transferred from simulation to physical robots~\citep{schaff2023sim}. A run proceeds in three phases: a warm-up of the policy, a co-optimization in which the policy and the mixture are updated in turn while components of lower return are removed, and a fine-tuning of the policy on the morphology that the run returns. The elements below follow the reimplementation used in the experiments (Section~\ref{ssec:s-baselines}).
\begin{itemize}
\item \textit{Morphology distribution.} Each component $k$ is a diagonal Gaussian over a latent vector $u\in\mathbb{R}^{d_m}$ in the units of $m$, and a sample is mapped into the box by clipping,
\begin{equation}
p_\phi(u)=\sum_{k\in\mathcal{K}_t}\alpha_k\,\mathcal{N}\bigl(u;\mu_k,\operatorname{diag}\sigma_k^2\bigr),
\qquad
m=\Pi_{\mathcal{M}}(u):=\min\bigl(\max(u,\,c-l),\,c+l\bigr),
\label{eq:pf-ejo-gmm}
\end{equation}
where $\mathcal{K}_t$ is the set of active components at iteration $t$ and $\phi_k=(\mu_k,\log\sigma_k)$. The weights are uniform, $\alpha_k=1/|\mathcal{K}_t|$, and are not learned. The $K$ initial components have random means and a fixed standard deviation. The score is evaluated at $u$, whereas the policy input and the return depend on the clipped $m$.
\item \textit{Shared policy.} One policy $\pi_\theta$ serves all components. It receives the morphology parameters in physical units together with the state and is trained by proximal policy optimization (PPO)~\citep{schulman2017proximalpolicyoptimizationalgorithms}.
\item \textit{Warm-up.} For the first $T_{\mathrm{w}}$ environment steps, only the policy is trained, on morphologies drawn uniformly from $\mathcal{M}$.
\item \textit{Co-optimization.} Each iteration resets the environments, selects one active component $k_t$ uniformly, and rolls out the policy for a fixed number of steps on morphologies drawn from this component; the policy is then updated on the rollout. The $n_t$ episodes completed in the rollout form the batch of the morphology update. Episodes cut off at the end of the rollout are excluded, so the batch overrepresents short episodes, which end with a fall, and is not an independent sample from the component. The selected component takes one Adam step along
\begin{equation}
\hat{g}_{k_t}=\frac{1}{n_t}\sum_{i=1}^{n_t}\nabla_{\phi_{k_t}}\log\mathcal{N}\bigl(u_i;\mu_{k_t},\operatorname{diag}\sigma_{k_t}^2\bigr)\,\frac{R_i-\bar{R}}{\hat{\sigma}_R+\epsilon},
\label{eq:pf-ejo-update}
\end{equation}
where $\bar{R}$ and $\hat{\sigma}_R$ are the mean and the standard deviation of the returns in the batch and $\epsilon=10^{-8}$. The batch mean acts as the baseline $b$ in \eqref{eq:pf-sf} but depends on the samples. At three predetermined times, the active components are ranked by their mean return since the previous ranking, and the lower half is removed; the last removal leaves one component.
\item \textit{Fine-tuning.} For the last $T_{\mathrm{ft}}$ environment steps, the morphology is fixed to the clipped mean $\Pi_{\mathcal{M}}(\mu_{k^*})$ of the surviving component $k^*$, and only the policy is trained. The run returns this morphology and the final policy.
\end{itemize}

\section{Surrogate gap and relative progress}\label{sec:gap}

Joint optimization compares morphologies by the return of the current policy rather than by the return of the best policy for each morphology. This section derives which part of the resulting gap distorts the morphology update (Section~\ref{ssec:pf-gap}) and why this part arises (Section~\ref{ssec:pf-progress}).

\subsection{Surrogate gap and update distortion}\label{ssec:pf-gap}

The disagreement between $F$ and $J(\theta;\cdot)$ is measured by the surrogate gap,
\begin{equation}
\Delta_\theta(m):=F(m)-J(\theta;m)\;\ge\;0,
\label{eq:pf-gap}
\end{equation}
which vanishes exactly where $\theta$ is optimal for $m$. Fig.~\ref{fig:cost_overview}(ii) contrasts a uniform gap with a non-uniform gap.

\paragraph{Expected update.}
The error of the morphology update depends on how the gap varies across morphologies, not on its magnitude. For a direct method, the error of the morphology gradient is the gradient of the gap at the current morphology (Appendix~\ref{app:direct}). For an indirect method, applying \eqref{eq:pf-score} to $F$ and to $J(\theta;\cdot)$ with $\theta$ held fixed gives
\begin{equation}
\nabla_\phi\E_{p_\phi}\bigl[F(m)\bigr]-\nabla_\phi\E_{p_\phi}\bigl[J(\theta;m)\bigr]=\E_{m\sim p_\phi}\bigl[s_\phi(m)\,\Delta_\theta(m)\bigr].
\label{eq:pf-indirect-bias}
\end{equation}
Since $\E_{p_\phi}[s_\phi]=0$, the right-hand side is the covariance between the score and the gap under $p_\phi$. A constant gap removes both errors, but the two conditions differ in scope: the direct error depends on the gap at the current morphology, and \eqref{eq:pf-indirect-bias} on the gap wherever $p_\phi$ places mass.

\paragraph{Error of a single update.}
Consider the estimator \eqref{eq:pf-sf} for a function $R:\mathcal{M}\to\mathbb{R}$ with the constant baseline $b_R:=\E_{m\sim p_\phi}[R(m)]$,
\begin{equation}
\hat{g}_R=\frac{1}{n}\sum_{i=1}^{n}s_\phi(m_i)\,\bigl(R(m_i)-b_R\bigr),
\label{eq:pf-sf-const}
\end{equation}
and write $\hat{g}_F$ and $\hat{g}_J$ for the estimators with $R=F$ and $R=J(\theta;\cdot)$ on the same draws $m_1,\dots,m_n$. The returns enter at their expected values; episode noise has zero mean given $m$, so it adds a separate term to the variance of $\hat{g}_J$ and leaves its mean unchanged. Let $\bar{\Delta}_{\theta,\phi}:=\E_{m\sim p_\phi}[\Delta_\theta(m)]$ be the mean gap and $\delta_{\theta,\phi}(m):=\Delta_\theta(m)-\bar{\Delta}_{\theta,\phi}$ the deviation from it. Since $b_J=b_F-\bar{\Delta}_{\theta,\phi}$, the mean gap cancels against the baseline, and
\begin{equation}
\hat{g}_J=\hat{g}_F-e,
\qquad
e:=\frac{1}{n}\sum_{i=1}^{n}s_\phi(m_i)\,\delta_{\theta,\phi}(m_i),
\label{eq:pf-pathwise}
\end{equation}
for every draw of $m_1,\dots,m_n$, with $\E[e]$ equal to the right-hand side of \eqref{eq:pf-indirect-bias}. A gap that is constant $p_\phi$-almost everywhere gives $e=0$ and $\hat{g}_J=\hat{g}_F$. The cancellation relies on the baseline: without it, a uniform gap would leave the expected update unchanged but would, in general, alter its variance.

\paragraph{Variance of the update.}
The variance of \eqref{eq:pf-pathwise} is
\begin{equation}
\Var\bigl[\hat{g}_J\bigr]=\Var\bigl[\hat{g}_F\bigr]+\Var[e]-2\Cov\bigl(\hat{g}_F,e\bigr),
\label{eq:pf-var}
\end{equation}
where $\Cov(x,y):=\E\bigl[\langle x-\E[x],\,y-\E[y]\rangle\bigr]$ and $\Var[x]:=\Cov(x,x)$. The cross term can take either sign, so a non-uniform gap may raise or lower the variance of the update. The error itself has the variance $\Var[e]=n^{-1}\bigl(\E_{p_\phi}\bigl[\|s_\phi\|^2\delta_{\theta,\phi}^2\bigr]-\bigl\|\E_{p_\phi}[s_\phi\delta_{\theta,\phi}]\bigr\|^2\bigr)$, which is dominated by morphologies with a large score norm and a large deviation.

\paragraph{Application to Base-JO.}
For Base-JO, the sampled variable is the latent $u$, $p_\phi$ is the density of the selected component, and $J(\theta;\Pi_{\mathcal{M}}(u))$ and $F(\Pi_{\mathcal{M}}(u))$ replace $J(\theta;m)$ and $F(m)$. The batch means satisfy $\bar{J}=\bar{F}-\bar{\Delta}_n$, so \eqref{eq:pf-pathwise} holds for the batch-mean baseline, and for any batch, once $\delta_{\theta,\phi}(m_i)$ is replaced by $\Delta_\theta(m_i)-\bar{\Delta}_n$. The expectations \eqref{eq:pf-indirect-bias} and \eqref{eq:pf-var} hold only approximately, because the batch is not an independent sample from the selected component (Section~\ref{ssec:pf-basejo}) and its baseline depends on the samples. The standardization in \eqref{eq:pf-ejo-update} also divides by the standard deviation of the returns in the batch, which a uniform gap leaves unchanged and a non-uniform gap generally changes. The results above concern estimators in which the returns enter by their values. The following remark considers an update in which they enter only by their ranks; \ours{} adopts such an update (Section~\ref{ssec:m-rank}).

\begin{rmk}[Rank-based update]\label{rmk:pf-rank}
A rank-based update replaces $R_i-b$ in \eqref{eq:pf-sf} by a weight that depends only on the rank of $R_i$ within the batch (the factor $1/n$ is absorbed into the weights),
\begin{equation}
\hat{g}^{\mathrm{rk}}=\sum_{i=1}^{n}w_{\rho_i}\,s_\phi(m_i),
\label{eq:pf-rank}
\end{equation}
where $\rho_i$ is the rank of $R_i$ among $R_1,\dots,R_n$ in ascending order and $w_1\le\dots\le w_n$ are fixed weights. Fix a batch $m_1,\dots,m_n$ evaluated with the same policy parameters $\theta$, and assume that the values $J(\theta;m_i)$ are pairwise distinct, as are the values $F(m_i)$. The update computed from $J(\theta;m_i)$ then differs from the update computed from $F(m_i)$ only if the order of at least one pair is reversed. A pair with $F(m_i)>F(m_j)$ is reversed exactly when $\Delta_\theta(m_i)-\Delta_\theta(m_j)>F(m_i)-F(m_j)$, that is, when the gap of the better morphology exceeds that of the other by more than their difference in value. The update is therefore unchanged whenever $J(\theta;\cdot)$ is a strictly increasing function of $F$ on the batch, whereas the standardized update \eqref{eq:pf-ejo-update} is guaranteed to be unchanged only when this function is positive affine (up to $\epsilon$). The size of the gap deviation of a sample does not scale its contribution to \eqref{eq:pf-rank}; its score $s_\phi(m_i)$ still does.

The statement concerns exact values of $J$ and $F$; episode noise in observed returns can reverse pairs independently of the gap. Nor does it make \eqref{eq:pf-rank} an unbiased estimate of $\nabla_\phi\E_{p_\phi}[F]$.
\end{rmk}

\subsection{Relative progress}\label{ssec:pf-progress}

The gap changes as the policy adapts to the morphologies. For one policy update $\theta_t\to\theta_{t+1}$, the adaptation rate of a morphology $m$ is the gain in its surrogate objective, $J(\theta_{t+1};m)-J(\theta_t;m)$, which equals the reduction of its gap and is negative when the update degrades the policy on $m$. The distortion is governed not by the adaptation rate but by the relative progress, the share of the initial gap that the policy has closed,
\begin{equation}
q_t(m):=1-\frac{\Delta_{\theta_t}(m)}{\Delta_{\theta_0}(m)},
\qquad
J(\theta_t;m)=\bigl(1-q_t(m)\bigr)J(\theta_0;m)+q_t(m)\,F(m),
\label{eq:pf-progress}
\end{equation}
where $\theta_0$ denotes the policy parameters at initialization, before the warm-up, and $q_t$ is defined where $\Delta_{\theta_0}(m)>0$. Equal adaptation rates lower every gap by the same amount, so $\delta_{\theta_t,\phi}$ remains at its initial value, which is in general nonzero. Under equal relative progress, $q_t(m)=q\in(0,1]$ for $p_\phi$-almost every $m$, the linearity of \eqref{eq:pf-sf-const} in $R$ gives $\hat{g}_{J_t}=(1-q)\,\hat{g}_{J_0}+q\,\hat{g}_F$ with $J_t:=J(\theta_t;\cdot)$: the update moves from that of the initial policy toward that of $F$ as $q$ grows. If, in addition, the initial policy attains the same return on every morphology, then $\hat{g}_{J_t}=q\,\hat{g}_F$, and the standardized update \eqref{eq:pf-ejo-update} is, up to $\epsilon$, the one that $F$ would give. A uniform gap is thus sufficient for an undistorted direction but not necessary.

When the relative progress differs across morphologies, a morphology of lower value on which the policy has progressed further can attain a higher return than one of higher value, and the distortions in \eqref{eq:pf-indirect-bias} and \eqref{eq:pf-var} persist in general. Two factors are expected to make it differ. The sampling frequency of a morphology is how often the morphology and its neighbors appear in the episodes that drive the policy update. Its learning difficulty is how hard it is for the policy to improve on it; for example, a morphology on which the robot falls easily is difficult. Section~\ref{sec:method} identifies where these two factors act in Base-JO and revises the design choices at these places.

\section{Progress-aware joint optimization}\label{sec:method}

\subsection{Overview}\label{ssec:m-overview}

\begin{figure}[t]
\centering
\includegraphics[width=\linewidth]{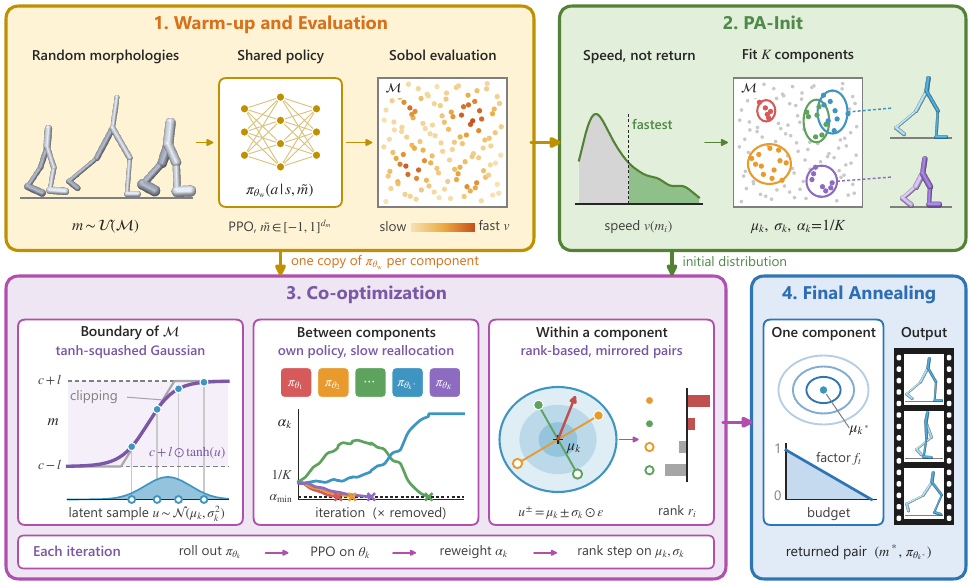}
\caption{Overview of \ours. The five stages are grouped into four panels, and each color denotes one of the $K$ mixture components. (1)~The warm-up trains a shared policy on random morphologies, and the warm-up evaluation measures the forward speed $v$ over the morphology space $\mathcal{M}$ (squares). (2)~\oursinit fits the components (ellipses) to the fastest morphologies. (3)~Co-optimization applies the prescriptions at three places. Boundary of $\mathcal{M}$: the TsG maps every latent sample $u$ into the box, whereas clipping maps all samples beyond a face to one value. Between components: each component has its own policy and is removed when its weight $\alpha_k$ falls to $\alpha_{\min}$. Within a component: the latent samples $u^{\pm}$ form pairs that are symmetric about the mean, and the returns enter the update through their centered ranks $r_i$. (4)~Final annealing multiplies the learning rates of the policy and of the remaining component by a factor $f_t$ that decreases to zero. The drawing is schematic: the curves, the points, and the morphologies and poses of the robots are illustrative and show no experimental results.}
\label{fig:m-pipeline}
\end{figure}

\ours keeps the joint structure of Base-JO and revises five of its design choices. Neither a uniform gap nor equal relative progress can be imposed directly, because both would require the true objective $F$; the prescriptions therefore reduce the differences in relative progress that a design choice creates, or limit the effect of the remaining differences on the morphology update. Fig.~\ref{fig:m-pipeline} illustrates the five stages of a run, and Algorithm~\ref{alg:m-ours} specifies them.

\begin{algorithm}[t]
\caption{\ours}
\label{alg:m-ours}
\begin{algorithmic}
\STATE \textbf{Input:} morphology box $(c,l)$; warm-up length $T_{\mathrm{w}}$; number of evaluation morphologies $N_{\mathrm{e}}$; budget $C_{\max}$; number of components $K$; learning rates $\eta_\phi$, $\eta_w$, $\lambda_{\mathrm{PPO}}$; removal threshold $\alpha_{\min}$
\STATE \textbf{Warm-up:} train $\pi_{\theta_{\mathrm{w}}}$ by PPO for $T_{\mathrm{w}}$ steps on $m\sim\mathcal{U}(\mathcal{M})$
\STATE \textbf{Warm-up evaluation:} run $\pi_{\theta_{\mathrm{w}}}$ on $N_{\mathrm{e}}$ morphologies of a Sobol sequence; record $v(m_i)$ by \eqref{eq:m-speed}
\STATE \textbf{\oursinit:} fit $K$ components to the fastest 30\%; set $(\mu_k,\sigma_k)$ by \eqref{eq:m-init}
\STATE $\ell_k\leftarrow0$, $\theta_k\leftarrow\theta_{\mathrm{w}}$ for $k=1,\dots,K$; $\mathcal{K}\leftarrow\{1,\dots,K\}$; $t\leftarrow0$; $C_0\leftarrow0$; $t_0\leftarrow\varnothing$
\WHILE{$C_t<C_{\max}$}
  \IF{$|\mathcal{K}|=1$ \textbf{and} $t_0=\varnothing$}
    \STATE $t_0\leftarrow t$ \hfill (start of final annealing)
  \ENDIF
  \STATE $f\leftarrow1$ if $t_0=\varnothing$, otherwise $f\leftarrow f_t$ \hfill \eqref{eq:m-anneal}
  \STATE Reset the parallel environments and allocate them to $k\in\mathcal{K}$ with expected shares $\alpha_k$
  \FOR{$k\in\mathcal{K}$ with at least one environment}
    \STATE Draw mirrored pairs $u^{\pm}=\mu_k\pm\sigma_k\odot\varepsilon$ and set $m^{\pm}=c+l\odot\tanh(u^{\pm})$ \hfill \eqref{eq:m-mirror}
    \STATE Roll out $\pi_{\theta_k}$ on these morphologies; record the returns $R$ of the eligible episodes
    \STATE Update $\theta_k$ by PPO with learning rate $f\lambda_{\mathrm{PPO}}$
  \ENDFOR
  \STATE Update $\ell_k$ for $k\in\mathcal{K}$ \hfill \eqref{eq:m-weight}
  \STATE Remove from $\mathcal{K}$ every $k$ with $\alpha_k\le\alpha_{\min}$ \hfill \eqref{eq:m-elim}
  \FOR{$k\in\mathcal{K}$ with enough eligible episodes}
    \STATE Rank-based update of $\phi_k=(\mu_k,\log\sigma_k)$ by Adam with learning rate $f\eta_\phi$ \hfill \eqref{eq:m-rank}
  \ENDFOR
  \STATE $C_{t+1}\leftarrow C_t+{}$environment steps of this iteration; $t\leftarrow t+1$
\ENDWHILE
\STATE \textbf{Output:} $m^*=c+l\odot\tanh(\mu_{k^*})$ and $\pi_{\theta_{k^*}}$, where $k^*$ is the remaining component
\end{algorithmic}
\end{algorithm}

The prescriptions depend on one another. Input normalization (Section~\ref{ssec:m-input}) comes first, because every other prescription presupposes a policy that adapts to individual morphologies. The warm-up policy is used twice: its evaluation locates the region in which the search starts (Section~\ref{ssec:m-init}), and a copy of it initializes the policy of every component. In co-optimization, the TsG determines which morphologies a component can sample (Section~\ref{ssec:m-tsg}), CwP and slow weight reallocation determine how the samples are divided among the components (Section~\ref{ssec:m-cwp}), and the rank-based update determines how the samples of one component move it (Section~\ref{ssec:m-rank}). The last two use only the episodes of eligible pairs: a mirrored pair is eligible only if two full-length episodes fit into the rest of the iteration when it starts.

\paragraph{Final annealing.}
Once a single component $k^*$ remains, at iteration $t_0$, the PPO learning rate $\lambda_{\mathrm{PPO}}$ and the Adam learning rates $\eta_\phi$ are multiplied by
\begin{equation}
f_t=\operatorname{clip}\Bigl(\frac{C_{\max}-C_t}{C_{\max}-C_{t_0}},\,0,\,1\Bigr),
\label{eq:m-anneal}
\end{equation}
where $C_t$ is the number of environment steps used before iteration $t$. The performance of PPO can collapse when training is prolonged~\citep{dohare2023overcoming}, and nonstationarity, which the moving morphology distribution adds, aggravates this collapse~\citep{moalla2024no}; the decay protects the pair that a run returns at its last iteration, $(m^*,\pi_{\theta_{k^*}})$ with $m^*=c+l\odot\tanh(\mu_{k^*})$. This stage replaces the fine-tuning of Base-JO, which fixes the morphology, trains only the policy, and thereby reduces the distribution of the morphology input abruptly to a single point.

\subsection{Input normalization}\label{ssec:m-input}

Morphology-specific adaptation requires a policy that distinguishes morphologies. Base-JO gives the policy the morphology in physical units (Section~\ref{ssec:pf-basejo}). In this form, the parameters occupy narrow intervals of different widths, so the morphology input varies little next to the state, and the policy hardly distinguishes morphologies (Section~\ref{ssec:r-input}). \ours therefore maps every parameter to $[-1,1]$ by its interval,
\begin{equation}
\tilde{m}=(m-c)\oslash l,
\label{eq:m-input}
\end{equation}
where $\oslash$ denotes elementwise division and $c$ and $l$ are the midpoints and half-widths in \eqref{eq:pf-box}. The state is normalized by running estimates of its mean and variance, so that its elements enter the policy on a scale comparable to that of $\tilde{m}$. The policy input is the concatenation of the normalized state and $\tilde{m}$. These two steps, the min–max scaling of the morphology parameters and the normalization of the state, are together referred to as input normalization.

\subsection{Progress-aware initialization}\label{ssec:m-init}

The warm-up return orders morphologies mainly by survival and can favor morphologies of low learning difficulty over morphologies of high value (Section~\ref{ssec:r-map}). An episode that ends with a fall accumulates reward over fewer steps, and the warm-up policy falls less often on morphologies that it controls easily. The warm-up return is itself a surrogate objective, $J(\theta_{\mathrm{w}};m)=F(m)-\Delta_{\theta_{\mathrm{w}}}(m)$, and by \eqref{eq:pf-progress} mixes the value of a morphology with the progress of the warm-up policy on it. An initialization chosen by this return would inherit the gap of the warm-up policy.

A random initialization, as in Base-JO, does not inherit this gap but only postpones the comparison: the choice of a region is left to the early comparisons of co-optimization, whose policies are still close to the warm-up policy, and the information from the warm-up evaluation is discarded.

\oursinit selects morphologies by forward speed instead of return. Speed is also measured under the warm-up policy and is not free of its gap, but it leaves out the part of the return on which a fall acts directly: the reward for staying upright and the number of steps over which reward is accumulated. Once a policy has adapted to a morphology, falls are expected to be rare, as for the returned pairs (Table~\ref{tab:r-cmp-perf}), and the value then differs between morphologies mainly through the forward term. The warm-up evaluation runs the warm-up policy $\pi_{\theta_{\mathrm{w}}}$ deterministically (the mean action) for two episodes on each of $N_{\mathrm{e}}$ morphologies drawn from a scrambled Sobol sequence over $\mathcal{M}$~\citep{sobol1967distribution,matousek1998l2}. The forward speed of a morphology is the forward reward per step over its evaluation episodes,
\begin{equation}
v(m)=\frac{\sum_{j=1}^{2}\sum_{h=0}^{H_{\tau_j}-1}r^{\mathrm{fwd}}(s_h,a_h)}{\sum_{j=1}^{2}H_{\tau_j}},
\label{eq:m-speed}
\end{equation}
where $\tau_1$ and $\tau_2$ are the two evaluation episodes of $m$ and $r^{\mathrm{fwd}}$ is the forward-progress term of the reward. Division by the episode length removes the direct effect of a fall: an episode is not scored lower merely because it is shorter, although a speed reached only shortly before a fall is not discounted either. \oursinit thus does not remove the gap from the early comparisons of co-optimization; it confines them to a region of fast morphologies. The initial components are fitted to the fastest morphologies in three steps, without further training.
\begin{enumerate}
\item Keep the morphologies whose speed lies in the top 30\% of the warm-up evaluation.
\item Fit a GMM with $K$ components and full covariance matrices to the kept morphologies by maximum likelihood, in the coordinates $z=\tfrac12(\tilde{m}+1)\in[0,1]^{d_m}$.
\item Keep the mean $\bar{m}_k$ of each component and its marginal standard deviations $\bar{\sigma}_k$, both converted to the units of $m$. Correlations are dropped because each component of the morphology distribution has a diagonal covariance, as in Base-JO. The fitted weights are discarded, and every component starts with $\alpha_k=1/K$, so that the initial allocation of samples favors no component.
\end{enumerate}
The mean, clipped to the central 98\% of every interval, and the standard deviation are transformed to the latent coordinates of the TsG (Section~\ref{ssec:m-tsg}) by inverting the squashing and, for the standard deviation, by the first-order delta method~\citep{oehlert1992note},
\begin{equation}
\mu_k=\operatorname{artanh}\bigl((\bar{m}_k-c)\oslash l\bigr),
\qquad
\sigma_k=\bar{\sigma}_k\oslash\bigl(l\odot(1-\tanh^2\mu_k)\bigr).
\label{eq:m-init}
\end{equation}
The delta method is a local approximation that is coarse for a mean close to the boundary; the latent parameters are kept within the bounds of Table~\ref{tab:s-hyp}. \oursinit replaces the random means and fixed standard deviations of Base-JO.

\subsection{Tanh-squashed Gaussian sampling}\label{ssec:m-tsg}

Clipping acts on the morphology update in two ways. First, it raises the sampling frequency of boundary morphologies: every latent sample outside the box maps to the nearest boundary point \eqref{eq:pf-ejo-gmm}, so the policy is expected to adapt further to boundary morphologies than to interior ones, which raises their return relative to their value and draws the mean toward the boundary. As the mean approaches the boundary, more samples are clipped, and the effect reinforces itself. Second, it separates the score from the return: samples that clip to the same point share one expected return, but their scores grow with their distance from the mean. Such a score leaves the gradient unbiased but raises its variance, as is known for clipped actions~\citep{fujita2018clipped}, and when the return of a boundary morphology exceeds the batch mean, it pushes the mean outward although the morphology no longer changes. The mean can therefore move beyond the boundary early in co-optimization, after which most samples of the component lie on the boundary.

The TsG replaces the clipping by a squashing function~\citep{haarnoja2018soft},
\begin{equation}
u\sim\mathcal{N}\bigl(\mu_k,\operatorname{diag}\sigma_k^2\bigr),
\qquad
m=c+l\odot\tanh(u).
\label{eq:m-tsg}
\end{equation}
The map is a bijection from $\mathbb{R}^{d_m}$ onto the interior of $\mathcal{M}$, so every sample lies inside $\mathcal{M}$, distinct latent samples map to distinct morphologies, and no morphology has positive probability. By the change of variables~\citep{rezende2015variational}, the density of a morphology differs from the Gaussian density of its latent sample by a Jacobian factor that does not depend on $\phi_k$, so the two have the same score. With $\varepsilon=(u-\mu_k)\oslash\sigma_k$,
\begin{equation}
\nabla_{\mu_k}\log p_{\phi_k}(m)=\varepsilon\oslash\sigma_k,
\qquad
\nabla_{\log\sigma_k}\log p_{\phi_k}(m)=\varepsilon\odot\varepsilon-\mathbf{1}.
\label{eq:m-tsg-score}
\end{equation}
The TsG removes the point mass on the boundary and the mismatch between score and return, but it does not keep the distribution away from the boundary: the distribution can approach a face through its own updates, so an optimum close to the boundary remains reachable, whereas one that lies exactly on the boundary can be approached but not attained.

Because the squashing is increasing in every coordinate, $c+l\odot\tanh(\mu_k)$ is the coordinate-wise median of a component and not its mean; a run returns this median in place of the clipped mean of Base-JO.

\subsection{Component-wise policy and slow weight reallocation}\label{ssec:m-cwp}

\paragraph{Component-wise policy.}
A shared policy can draw the updates of all components toward the component to which it adapts first. The shared policy of Base-JO tends to improve first on the morphologies that it samples often and learns easily; although the components are selected with equal probability, they overlap, and a region that several of them cover is sampled more often than the rest. This improvement also raises the surrogate objective of nearby morphologies drawn from other components, whose updates can then be drawn toward the region in which the policy already performs well.

CwP removes this interference. Each component $k$ has its own policy $\pi_{\theta_k}$, with its own value function and state-normalization statistics, which starts from the warm-up policy and is trained only on the episodes of its component. The surrogate objective of a morphology drawn from component $k$ is then $J(\theta_k;m)$, which a policy update of another component does not change. The cost is that each policy receives only the episodes of its component.

\paragraph{Slow weight reallocation.}
CwP does not equalize the relative progress of the component policies. Components are still compared by the returns of their own policies, so a component whose policy has progressed further leads early; such a lead reflects progress as well as value, and the part due to progress is expected to shrink as the other policies adapt. The halving of Base-JO keeps whichever components lead at fixed times. \ours instead delays the consequence of an early lead: the mixture weights are $\alpha_k=\exp(\ell_k)/\sum_{j\in\mathcal{K}_t}\exp(\ell_j)$, and the logits move by the standardized difference between the mean return of each component and that of all components,
\begin{equation}
\ell_k\leftarrow\ell_k+\eta_w\,\frac{\bar{R}_k-\bar{R}}{\hat{\sigma}_R+\epsilon},
\qquad
k\in\mathcal{K}_t,
\label{eq:m-weight}
\end{equation}
where $\bar{R}_k$ is the mean return of the eligible episodes of component $k$ in the iteration, $\bar{R}$ and $\hat{\sigma}_R$ are the mean and the standard deviation over the eligible episodes of all components, and $\epsilon$ is the constant in \eqref{eq:pf-ejo-update}. Each iteration allocates the environments to the active components in proportion to $\alpha_k$, whereas Base-JO selects one component per iteration. Because $\eta_w$ is small and the step has no momentum, a component loses its share only through a deficit that persists over many iterations. The reallocation itself makes the sampling frequency differ between components, since a larger weight brings more episodes and more policy updates, so a lead can reinforce itself; the small $\eta_w$ slows this feedback but does not remove it.

\paragraph{Removal.}
A component is removed, and its policy and distribution are frozen, when
\begin{equation}
\alpha_k\le\alpha_{\min}=1/32.
\label{eq:m-elim}
\end{equation}
The threshold follows from the 16 parallel environments of the experiments: a component with $\alpha_k<1/32$ would receive no environment in more than half of the iterations (Appendix~\ref{app:implementation}). Slow weight reallocation and this rule replace the uniform, fixed weights and the halving of Base-JO.

\subsection{Rank-based update with mirrored sampling}\label{ssec:m-rank}

\paragraph{Tail samples.}
Within a component, a single rare sample in the tails can dominate the update, because it can combine a large gap deviation with a large score. The density of a Gaussian component decreases with the distance from its mean, so a morphology in the tails and its neighbors are sampled rarely, and the policy of the component is expected to adapt to them later, which makes their gap deviate from the mean gap. The score with respect to the mean, $\varepsilon\oslash\sigma_k$ in \eqref{eq:m-tsg-score}, grows with the same distance, and the variance term $\Var[e]$ in \eqref{eq:pf-var} weights the squared gap deviation of a morphology by its squared score norm. Such a sample can therefore reverse the direction of the update. The same gap also acts systematically on the standard deviation: the score with respect to $\log\sigma_k$ is positive in the tails, so a larger gap there lowers the expected update of $\log\sigma_k$ \eqref{eq:pf-indirect-bias}.

\paragraph{Rank-based update.}
The rank-based update replaces the returns of a component by their ranks. Within component $k$ and iteration $t$, the returns $R_1,\dots,R_n$ of the eligible episodes become centered ranks,
\begin{equation}
r_i=\frac{\rho_i-1}{n-1}-\frac12\in\Bigl[-\frac12,\frac12\Bigr],
\qquad
\hat{g}_k=\frac1n\sum_{i=1}^{n}\frac{r_i}{\hat{\sigma}_r}\,\nabla_{\phi_k}\log p_{\phi_k}(m_i),
\label{eq:m-rank}
\end{equation}
where $\rho_i$ is the rank of $R_i$ among the $n$ returns in ascending order, with ties assigned their average rank, and $\hat{\sigma}_r$ is the standard deviation of the centered ranks. The parameters $\phi_k=(\mu_k,\log\sigma_k)$ take one Adam step~\citep{kingma2015adam} along $\hat{g}_k$ with the learning rates $\eta_\phi$. This use of ranks follows the fitness shaping of natural evolution strategies~\citep{wierstra2014natural} and the centered rank transformation of~\citet{salimans2017evolution}, and it replaces the standardized returns of Base-JO \eqref{eq:pf-ejo-update}.

\paragraph{Batch construction.}
Every environment is reset at the start of an iteration and the policy is updated only after the rollout, as in Base-JO, so all returns of the batch come from the same policy parameters $\theta_k$. \ours changes which episodes enter the batch: only the episodes of eligible pairs are used. A pair is eligible only if two full-length episodes fit into the rest of the iteration when it starts (Section~\ref{ssec:m-overview}), so its inclusion does not depend on how long its episodes last, whereas a batch of all completed episodes, as in Base-JO, favors short episodes, which end with a fall (Appendix~\ref{app:implementation}).

\paragraph{Effect of the gap.}
The gap changes the rank-based update only by reversing the order of two samples. Since all returns of the batch come from the same policy parameters, \eqref{eq:m-rank} is an instance of \eqref{eq:pf-rank} with $w_{\rho}=(\rho-1)/(n-1)-\frac12$ up to the common factor $1/(n\hat{\sigma}_r)$. Remark~\ref{rmk:pf-rank} therefore applies to the expected returns: the size of the gap deviation of a sample no longer scales its contribution, and the order is kept whenever $J(\theta_k;\cdot)$ increases with $F$ on the batch, a weaker condition than a uniform gap. Episode noise in the observed returns can reverse the order as well.

Ranks also bound the influence of a single return, but not that of its score. The magnitude of a standardized return can reach $\sqrt{n-1}$, whereas $|r_i|/\hat{\sigma}_r$ stays below $\sqrt{3}$ when the returns are distinct. The score still scales the contribution, so a sample in the tails keeps a large weight.

\paragraph{Mirrored sampling.}
Mirrored sampling pairs every sample with one of equal score norm: the morphologies of each component are drawn in pairs that are symmetric about the mean,
\begin{equation}
u^{\pm}_j=\mu_k\pm\sigma_k\odot\varepsilon_j,
\qquad
\varepsilon_j\sim\mathcal{N}(\mathbf{0},I),
\label{eq:m-mirror}
\end{equation}
as in the mirrored sampling of evolution strategies~\citep{brockhoff2010mirrored,salimans2017evolution}. It is the sampling design of the rank-based update, not a separate prescription. By \eqref{eq:m-tsg-score}, the scores of the two members of a pair have opposite signs with respect to the mean and are equal with respect to the log standard deviation. Writing $A_j^{\pm}=r_j^{\pm}/\hat{\sigma}_r$ for the normalized ranks of a pair, the update of the mean becomes
\begin{equation}
\hat{g}_{\mu_k}=\frac1n\sum_{j}\bigl(A_j^{+}-A_j^{-}\bigr)\,\varepsilon_j\oslash\sigma_k,
\label{eq:m-mirror-mean}
\end{equation}
so a pair moves the mean only by the rank difference between its two members. The two members are equally far from the mean in the latent coordinates, so a gap deviation that stems from this distance is expected to be similar for both and to change their rank difference little; the cancellation is approximate, because the ranks are taken over the whole batch. The gradient of $\log\sigma_k$ receives $\frac1n(A_j^{+}+A_j^{-})(\varepsilon_j\odot\varepsilon_j-\mathbf{1})$ from each pair, a sum instead of a difference, so the systematic effect on the standard deviation remains.

\section{Experimental setup}\label{sec:setup}

\subsection{Environment and morphology space}\label{ssec:s-env}

The experiments use Walker2d-v5 of Gymnasium~\citep{towers2026gymnasium}, simulated in MuJoCo~\citep{todorov2012mujoco}. The morphology consists of eight capsule dimensions ($d_m=8$): the radius and the half-length of the torso, thigh, leg, and foot, with the two legs sharing their six parameters. Each parameter ranges from $0.5$ to $2.0$ times its default value (Table~\ref{tab:s-morph}), which defines $c$ and $l$ in \eqref{eq:pf-box}.

The reward is the default of the task,
\begin{equation}
r(s,a)=\dot{x}+\mathbf{1}[\text{healthy}]-10^{-3}\,\|a\|^{2},
\label{eq:s-reward}
\end{equation}
where $\dot{x}$ is the forward velocity of the torso over one control step (the term $r^{\mathrm{fwd}}$ in \eqref{eq:m-speed}), the indicator equals one at every step in which the robot is healthy, and the last term is the control cost.

An episode terminates when the robot falls, that is, when the torso height or the pitch angle leaves its healthy range, $[0.8,2.0]$~m and $\pm1$~rad for the default morphology. The height bounds are scaled by the ratio of the standing torso height of a morphology to that of the default, so that a shorter robot is not counted as fallen while it stands. Because a fall ends the episode, the return reflects survival as well as forward speed: a morphology on which the current policy stays upright can obtain a higher return than a faster one on which it still falls. Episodes are truncated at $H=600$ steps instead of the default 1000, which allows more morphologies to be evaluated within a budget.

\begin{table}[t]
\centering
\caption{Default capsule dimensions (m).}
\label{tab:s-morph}
\small
\begin{adjustbox}{max width=\linewidth}
\begin{tabular}{@{}lcc@{}}
\toprule
Part & Radius & Half-length \\
\midrule
Torso & 0.05 & 0.20 \\
Thigh & 0.05 & 0.225 \\
Leg & 0.04 & 0.25 \\
Foot & 0.06 & 0.10 \\
\bottomrule
\end{tabular}
\end{adjustbox}
\end{table}

\subsection{Baselines}\label{ssec:s-baselines}

The baselines cover the paradigms of Section~\ref{ssec:rw-codesign}: a basic bilevel method, two accelerated bilevel methods, and a joint method with budgets of 100M and 1B environment steps. Appendix~\ref{app:comparison} gives further settings.

\paragraph{Basic bilevel method.}
\emph{Bilevel 1B} combines the covariance matrix adaptation evolution strategy (CMA-ES)~\citep{hansen2001completely} with a DRL inner loop. This combination is a common baseline~\citep{jackson2021orchid,he2024morph}, although its cost is high.

\paragraph{Accelerated bilevel methods.}
Coadapt~\citep{luck2020data} and CoSIL~\citep{hernandez2025co} train a policy for each morphology by soft actor-critic (SAC)~\citep{haarnoja2018soft}, initialized from a population policy trained on the data of all morphologies, and alternate between morphologies that maximize the population critic, a surrogate of the value, and morphologies sampled at random. CoSIL adds a self-imitation term with weight $\omega=0.1$; $\omega=0$ reduces the same implementation to Coadapt. Their budget is set by the number of morphologies and training episodes, not by environment steps. Each run trains policies for 29 morphologies: five initial ones (the default design and four fixed random designs) for 300 episodes each, as in Coadapt, and 24 further ones, the number of designs in Table~I of CoSIL, for 1000 episodes each. The 100 episodes of the original papers were raised to 1000 because the design surrogate failed with 100.

\paragraph{Joint method.}
The joint baseline is the reimplementation of Base-JO described in Section~\ref{ssec:pf-basejo}. \emph{Base-JO 1B} uses the budget of 1B environment steps of the original studies~\citep{schaff2019jointly,schaff2022nlimb,schaff2023sim}. For a comparison with \ours under its budget of 100M steps, three variants of \emph{Base-JO 100M} use the policy optimizer, network architecture, and rollout size of \ours (Table~\ref{tab:s-hyp}); Table~\ref{tab:s-basejo} lists the remaining settings and the departures from the original description.
\begin{itemize}
\item \emph{Base-JO 100M (raw)} receives the morphology in physical units and the unnormalized state, as in the original method.
\item \emph{Base-JO 100M (norm.)} uses input normalization (Section~\ref{ssec:m-input}), the first prescription of \ours.
\item \emph{Base-JO 100M (matched)} adds to the (norm.) variant the learning rates that \ours uses for the morphology distribution, as a control for the effect of these learning rates.
\end{itemize}

\begin{table}[t]
\centering
\caption{Base-JO as described by~\citet{schaff2019jointly} and the two implementations used here. --: not specified in the original description. A total budget includes its warm-up steps.}
\label{tab:s-basejo}
\small
\begin{tabular}{@{}>{\raggedright\arraybackslash}p{0.17\linewidth}>{\raggedright\arraybackslash}p{0.25\linewidth}>{\raggedright\arraybackslash}p{0.27\linewidth}>{\raggedright\arraybackslash}p{0.22\linewidth}@{}}
\toprule
 & Original & Base-JO 1B & Base-JO 100M \\
\midrule
Simulator & Roboschool & Gymnasium MuJoCo v5 & as 1B \\
Budget (steps) & 1B & as Original & 100M \\
Warm-up & 100M; policy only & as Original & 10M; policy only \\
Removal & lowest-return half every 100M & upper half kept at $(3,5,7)\times10^{8}$ & upper half kept at $(3,5,7)\times10^{7}$ \\
Fine-tuning & last 100M & as Original & last 10M \\
Samples outside $\mathcal{M}$ & clipped & as Original & as Original \\
Component per iteration & one active component, chosen uniformly & as Original & as Original \\
Initialization & 8 components; random means, fixed standard deviations & as Original & as Original \\
Returned morphology & clipped mean of the surviving component & as Original & as Original \\
Policy & PPO; $3\times128$, tanh & PPO; $2\times128$, tanh & as 1B \\
Learning rate of $\phi_k$ & -- & $5\times10^{-5}$ & $5\times10^{-4}$, or matched to \ours (see text) \\
Morphology input & parameters appended to the state (raw) & as Original & raw or normalized (see text) \\
\bottomrule
\end{tabular}
\end{table}

\subsection{Evaluation and metrics}\label{ssec:s-metrics}

The metrics follow the two factors of the cost of a desired solution (Section~\ref{sec:intro}): the cost of one run and the expected number of runs, the latter estimated from the returns of the pairs that the runs return.

\paragraph{Evaluation of returned pairs.}
Each method returns a pair by its own rule.
\begin{itemize}
\item \textit{\ours.} The median morphology $m^*$ of the remaining component with the policy and the state-normalization statistics of that component (Section~\ref{ssec:m-overview}). If several components remain at the end of the budget, the median of each is evaluated with its own policy for four deterministic episodes, and the pair of highest return is returned.
\item \textit{Base-JO.} The clipped mean of the surviving component with the final policy (Section~\ref{ssec:pf-basejo}).
\item \textit{Bilevel 1B.} The best candidate of the last generation with its policy.
\item \textit{Coadapt and CoSIL.} The morphology of highest mean return over five deterministic episodes, evaluated with its own policy immediately after its training, with that policy.
\end{itemize}
All returned pairs are evaluated by one procedure, the common evaluation. The morphology is fixed, and the policy is run deterministically for 100 episodes of at most $H$ steps, with reset seed $10000+i$ for episode $i=0,\dots,99$. The policy receives its input in the format of its training, with the state-normalization statistics fixed at their saved values.

Four quantities are averaged over the evaluation episodes: the return, the cumulative forward reward $\sum_h\dot{x}_h$, the cumulative control cost $10^{-3}\sum_h\|a_h\|^{2}$, and the fraction of episodes that reach $H$ steps without a fall. The return is the objective of all methods. For each method, the mean, the standard deviation (with Bessel's correction), and the minimum of the return over seeds are reported; the minimum is the worst outcome of a single run.

\paragraph{Cost of a desired solution.}
The cost of one run, $C_{\mathrm{run}}$, is the mean cost over seeds from the start of a run until it returns a pair, in environment steps and in wall-clock time. Environment steps compare methods independently of their implementations; wall-clock time also includes the computation of policy training, which differs between on-policy PPO and off-policy SAC. The environment steps include those of the warm-up, the warm-up evaluation, and the monitoring episodes of co-optimization.

A run succeeds at a target return $R^{\ast}$ if the return of its pair in the common evaluation reaches $R^{\ast}$, and the success rate $\hat{p}(R^{\ast})$ of a method is the fraction of its $S$ runs that succeed. If independent runs are repeated until one succeeds, the expected number of runs and the expected cost are
\begin{equation}
N(R^{\ast})=\frac{1}{\hat{p}(R^{\ast})},
\qquad
C(R^{\ast})=C_{\mathrm{run}}\,N(R^{\ast}).
\label{eq:s-cost}
\end{equation}
If no run reaches the target, $N$ and $C$ cannot be estimated; the tables then report the success count 0/5 and a dash for the cost.

$C(R^{\ast})$ adapts the expected running time of a restarted solver in black-box optimization benchmarking~\citep{hansen2021coco} to runs of a fixed budget, with two differences. A run succeeds if its returned pair reaches the target in the common evaluation, not if the target is reached at any time during the run, because the value of a morphology cannot be observed while a run is in progress; a successful run is therefore charged its full cost. The compared methods set their schedules by the total budget, so $C$ holds for the budgets tested and does not predict the cost under other budgets.

Because a single target is arbitrary, $\hat{p}$ and $C$ are reported over the full range of $R^{\ast}$ (Fig.~\ref{fig:r-cmp-target}), and the tables report two types of targets. The reference target $R_1^{\ast}$ is the mean return of Base-JO 1B, representing the performance of the method on which this study builds under its original budget. It measures the cost required for a method to reproduce that performance. The demanding targets reflect the objective of co-design itself. Since co-design is an optimization problem, the goal is to find the highest-performing solution (Section~\ref{sec:intro}), although the optimal task return is unknown. The highest return across all 40 runs in the comparison, $R_{\max}=6724$, is therefore used as the best-known return, and the targets are defined as fractions of it: $R^{\ast}(\rho)=\rho R_{\max}$, where $\rho$ ranges from $0.70$ to $0.90$ in increments of $0.05$. Table~\ref{tab:r-cmp-cost} reports costs at $R_2^{\ast}=R^{\ast}(0.75)=5043$, while Table~\ref{tab:r-cmp-demanding} reports success counts and costs at all five target levels, allowing the conclusions to be assessed across different choices of $\rho$. $R_{\max}$ is a lower bound on the optimum and was attained by a PA-JO run. The highest return achieved by any other method was $6065$ (CoSIL), corresponding to $90\%$ of $R_{\max}$.

\paragraph{Uncertainty.}
Every method is run with the seeds 41--45. Five seeds resolve $\hat{p}$ coarsely: five successes in five runs leave a 95\% Clopper--Pearson lower bound of $0.48$ on the success probability. Appendix~\ref{app:comparison} therefore reports 95\% confidence intervals for $N$ and for the cost ratio to Base-JO 1B, as recommended for evaluations with few runs~\citep{agarwal2021deep}. Mean returns are compared by bootstrap confidence intervals of their difference and by two-sided Welch's $t$-tests, because equal seed numbers do not pair the runs of different methods. The $p$-values are uncorrected unless the Holm correction over the seven comparisons with \ours is stated.

\subsection{Implementation details}\label{ssec:s-protocol}

Table~\ref{tab:s-hyp} lists the settings of \ours.

\begin{table}[t]
\centering
\caption{Settings of \ours.}
\label{tab:s-hyp}
\small
\begin{tabular}{@{}>{\raggedright\arraybackslash}p{0.46\linewidth}>{\raggedright\arraybackslash}p{0.48\linewidth}@{}}
\toprule
Setting & Value \\
\midrule
\multicolumn{2}{@{}l}{\textit{Policy and PPO}} \\
Policy and value networks & $2\times128$, tanh \\
Policy input & normalized state and $\tilde{m}$ \eqref{eq:m-input} \\
State normalization & running mean and variance, clip 10 \\
Learning rate $\lambda_{\mathrm{PPO}}$ & $3\times10^{-4}$ \\
Rollout per iteration & 16 environments $\times$ 4096 steps \\
Minibatch size, epochs & 64, 10 \\
Discount $\gamma$, $\lambda$ of generalized advantage estimation & 0.995, 0.95 \\
Clip range, entropy coefficient & 0.2, 0.001 \\
Value coefficient, gradient-norm clip & 0.5, 0.5 \\
Advantage normalization & per minibatch (warm-up), per buffer (co-optimization) \\
Target KL divergence & none \\
\midrule
\multicolumn{2}{@{}l}{\textit{Warm-up, warm-up evaluation, and \oursinit}} \\
Warm-up length $T_{\mathrm{w}}$ & $1.0027\times10^{7}$ steps \\
Warm-up morphologies & 131{,}072 drawn uniformly from $\mathcal{M}$ \\
Warm-up evaluation & $N_{\mathrm{e}}=8192$ scrambled Sobol points, 2 deterministic episodes each \\
Selection & top 30\% of $v(m)$ \\
Mixture fit & $K=5$, full covariance, in $z$; 2 initializations, covariance regularization $10^{-4}$ \\
\midrule
\multicolumn{2}{@{}l}{\textit{Co-optimization and final annealing}} \\
Learning rate $\eta_\phi$, mean & 0.01 \\
Learning rate $\eta_\phi$, log standard deviation & 0.01 \\
Optimizer of $\phi_k$ & Adam, $\beta=(0.9,0.999)$ \\
Bounds & $\mu_k\in[-4,4]$, $\sigma_k\in[0.01,3]$ \\
Mixture weights & $\eta_w=0.03$, start $1/K$, $\alpha_{\min}=1/32$ \\
Minimum eligible episodes & 10 \\
Budget $C_{\max}$ & 100M steps \\
\bottomrule
\end{tabular}
\end{table}

\paragraph{Learning rates of the morphology distribution.}
The learning rates of the morphology distribution differ from those of Base-JO. For the log standard deviations, \ours uses $0.01$, which is 20 times the $5\times10^{-4}$ of Base-JO 100M. For the means, the two methods apply their learning rates in different coordinates: Base-JO in physical units, \ours in the latent coordinates $u$ of the TsG. With $z=\tfrac{1}{2}(1+\tanh u)$ the normalized coordinate, in which every interval has unit width, a step in $u$ changes $z$ by the factor $2z(1-z)\le0.5$. In the runs of \ours, the component means changed in $z$ by $0.37$ times their total change in $u$, summed over components and parameters before final annealing. The latent learning rate of $0.01$ thus corresponds to $0.0037$ in $z$, that is, to $0.0037$ times the interval width $2l_j$ of parameter $j$. Base-JO 100M (matched) uses this converted learning rate for the means, which is $0.44$ to $2.8$ times $5\times10^{-4}$ depending on the parameter, and $0.01$ for the log standard deviations; it therefore differs from the (norm.) variant mainly in the learning rate of the log standard deviations.

\paragraph{Software and hardware.}
The PPO-based runs of 100M steps use Stable-Baselines3~\citep{raffin2021stable} (version 2.7.1a0), PyTorch 2.9.0, Gymnasium 1.2.2, and MuJoCo 3.3.5 on the CPU, with 16 environment processes per run; Coadapt and CoSIL also use a GPU. The runs were distributed over several machines, so all wall-clock times are converted to the time on one desktop by machine factors measured on identical workloads (Appendix~\ref{app:comparison}).

\section{Results}\label{sec:results}

Section~\ref{ssec:r-input} examines whether a policy uses its morphology input, which bears on the budget of one run. Section~\ref{ssec:r-map} examines which signal of the warm-up evaluation predicts the value of a morphology. Section~\ref{ssec:r-comparison} compares \ours with the baselines in performance and in the cost of a desired solution. Section~\ref{ssec:r-ablation} removes the prescriptions one at a time to identify which distortions reappear.

\subsection{Morphology-conditioned policy input}\label{ssec:r-input}

A policy that received the raw morphology parameters made little use of them. Table~\ref{tab:r-input} compares three input forms: raw parameters, min--max scaling \eqref{eq:m-input}, and min--max scaling with state normalization.

The input-swap test measures how much a policy relies on its morphology input. For each input form, a shared policy was trained by PPO for $2\times10^{7}$ steps on morphologies drawn uniformly from the central 80\% of every interval. Each of 16 test morphologies $m_i$ was then run for 16 episodes with each test morphology $m_j$ as the morphology input. The self-input gain of $m_i$ is the return with its own input minus the mean return with the other 15 inputs; it is zero for a policy that ignores its input, as the control with zeroed input confirms.

The policy relied on its morphology input only with min--max scaling. With raw input, the self-input gain was $7\pm6$ (mean $\pm$ standard error over the 16 test morphologies), and the own input gave the highest return for none of the 16. Min--max scaling raised the gain to $459\pm36$, and state normalization to $553\pm37$. The mean return on the test morphologies rose from 1198 with raw input to 1339 with min--max scaling and state normalization, against 1041 with zeroed input. These results, from one training seed per input form, support the input normalization of \ours (Section~\ref{ssec:m-input}): adaptation to individual morphologies requires a morphology input that the policy can distinguish. Section~\ref{ssec:r-ablation} examines the effect of the input form on co-optimization.

\begin{table}[t]
\centering
\caption{Effect of the morphology input form. Self-input gain: return with the policy given its own morphology minus the mean return with the other test morphologies as input (mean $\pm$ standard error over 16 test morphologies). Co-optimization rows: mean $\pm$ standard deviation over evaluation episodes. Every entry comes from a single training seed. Zeroed: morphology input replaced by zeros; + norm.: with state normalization (the form used by \ours); --: not run.}
\label{tab:r-input}
\small
\begin{adjustbox}{max width=\linewidth}
\begin{tabular}{@{}>{\raggedright\arraybackslash}p{0.27\linewidth}>{\raggedright\arraybackslash}p{0.22\linewidth}rrrr@{}}
\toprule
Experiment & Measure & Zeroed & Raw & Min--max & Min--max + norm. \\
\midrule
Input-swap test, shared policy ($2\times10^{7}$ steps) & Self-input gain & 0 & $7\pm6$ & $459\pm36$ & $553\pm37$ \\
 & Own input best (of 16) & -- & 0 & 5 & 6 \\
 & Mean return on test morphologies & 1041 & 1198 & 1270 & 1339 \\
\midrule
\ours (100M steps) & Common evaluation & -- & $5110\pm858$ & -- & $6174\pm573$ \\
\bottomrule
\end{tabular}
\end{adjustbox}
\end{table}

\subsection{Ease--value map}\label{ssec:r-map}

The ease--value map examines which signal of the warm-up evaluation predicts the value $F(m)$ of a morphology. Three signals are available without further training: the warm-up return, survival, and the forward speed $v(m)$ \eqref{eq:m-speed}. The warm-up return is a surrogate objective and predicts $F(m)$ only to the extent that the gap of the warm-up policy is uniform across morphologies (Section~\ref{ssec:m-init}). Survival and speed are the two ways in which an episode accumulates reward: by lasting longer and by moving faster. The ease axis of the map is the warm-up return: a morphology is easy if the warm-up policy already attains a high return on it.

\paragraph{Design.}
Forty morphologies were selected from the warm-up evaluation of one warm-up policy (seed 42), ten from each of four strata: survive--fast, survive--slow, fall--fast, and fall--slow. A morphology is fast if its speed is at or above the 70\% quantile of the evaluation and slow if it is at or below the 30\% quantile; it survives if both evaluation episodes reach the horizon and falls if both terminate early. Each morphology was then trained alone by PPO with the warm-up settings, and its return after training serves as an estimate of its value.

The estimate $\hat{F}(m)$ is the mean of the last three evaluations of the deterministic policy, each over 16 episodes, at intervals of $524{,}288$ steps. It was taken at $2.10\times10^{7}$ steps for the first five morphologies of each stratum ($n=20$) and, for comparison, at $1.05\times10^{7}$ steps for all 40. Because training is finite, $\hat{F}(m)$ underestimates $F(m)$ where training has not converged. The differences between morphologies nevertheless exceed the variation over training seeds: the standard deviation of $\hat{F}(m)$ over the 20 morphologies was 571, against 62 over training seeds, estimated from four repetitions with a different training seed. These repetitions and four further reference morphologies are excluded from the statistics.

\begin{figure}[t]
\centering
\includegraphics[width=\linewidth]{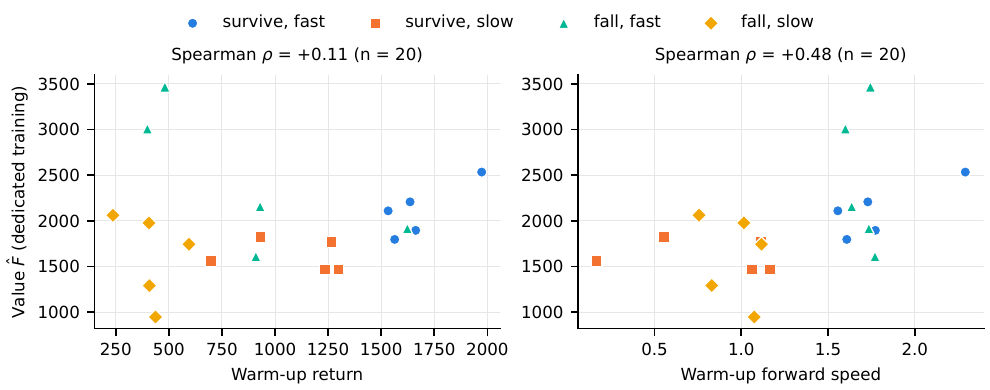}
\caption{Ease--value map. Each point is a morphology selected from the warm-up evaluation and trained alone from the warm-up policy; the vertical axis is its value estimate $\hat{F}$. Left: warm-up return. Right: forward speed in the warm-up evaluation. $\hat{F}$ was taken at $2.10\times10^{7}$ steps ($n=20$). Colors and markers give the stratum in the warm-up evaluation. One warm-up seed.}
\label{fig:r-map}
\end{figure}

\paragraph{Signals and value.}
The value was correlated with speed, whereas no correlation with the warm-up return was resolved. Over the 20 morphologies, the Spearman correlation with $\hat{F}(m)$ was $+0.48$ (bootstrap 95\% interval $[+0.07,+0.76]$) for speed, $+0.11$ ($[-0.38,+0.61]$) for the warm-up return, and $-0.18$ ($[-0.61,+0.36]$) for the episode length, which measures survival (Fig.~\ref{fig:r-map}). The mean value of the fast strata exceeded that of the slow strata by $+659$ ($[+291,+1052]$), whereas the survive and fall strata differed by $-154$ ($[-537,+226]$).

Two checks, with shorter training and with all 40 morphologies, gave the same correlation with speed but did not resolve an advantage of speed over the warm-up return. The same 20 morphologies at $1.05\times10^{7}$ steps gave the same order of the signals (speed $+0.56$, warm-up return $+0.19$), so the order does not stem from the longer training. Over all 40 morphologies at $1.05\times10^{7}$ steps, speed again had the highest correlation ($+0.60$, $[+0.37,+0.76]$), but the warm-up return was also correlated with value ($+0.48$, $[+0.17,+0.75]$); the fast and slow strata still differed in mean value ($+712$, $[+462,+972]$), whereas the survive and fall strata did not ($+195$, $[-90,+445]$). At $2.10\times10^{7}$ steps, the correlation with speed exceeded that with the warm-up return by $+0.37$, a difference that was not resolved ($[-0.13,+0.85]$, paired bootstrap). The selection of strata at the extremes of speed also favors speed.

\paragraph{Warm-up return and survival.}
The warm-up return ranked morphologies primarily by survival. Over the warm-up evaluations of the five runs of \ours, its Spearman correlation with the episode length ranged from $+0.79$ to $+0.87$ and its correlation with speed from $+0.23$ to $+0.48$, while speed was nearly uncorrelated with the episode length ($-0.25$ to $-0.04$). The two rankings therefore select different morphologies: of the fastest 30\%, which \oursinit uses, 62\% to 91\% fell in at least one evaluation episode, and their median warm-up return lay between the 48th and the 80th percentile.

A fall under the warm-up policy did not indicate a low value. The two morphologies of highest value, $\hat{F}(m)=3465$ and $3007$, belonged to the fall--fast stratum, with warm-up returns at the 12th and 7th percentiles of the warm-up evaluation; the highest value in the survive--fast stratum was 2533. Their episodes terminated early, so the warm-up policy collected little reward on them, which gives a large gap $\Delta_{\theta_{\mathrm{w}}}$.

The warm-up return ranked some morphologies of high value low, but none of low value high beyond the training-seed noise. A hard--high-value morphology, which a selection by warm-up return would miss, has a warm-up return in the lower half of the map and a value in the top quarter; an easy--low-value morphology, which such a selection would wrongly favor, has a warm-up return in the top quarter and a value below the median. Three morphologies were hard--high-value, among them the two of highest value. One was easy--low-value, with a value 64 below the median, within the training-seed noise.

The morphologies returned by \ours were also ranked low by the warm-up return, yet they reached high returns. The warm-up policy of each run was evaluated on the returned morphology of that run with deterministic actions over 256 episodes, and the mean return was ranked among the 8192 morphologies of the warm-up evaluation, each evaluated over two episodes. In all five runs, it lay in the lower half, at the 41st, 13th, 3rd, 8th, and 9th percentiles for seeds 41 to 45, and the warm-up policy fell in at least 99\% of these episodes. The 50 evaluated morphologies closest to a returned morphology were ranked higher, at the 27th to 65th percentile on average, so the warm-up return varied strongly in the neighborhood of the returned morphologies. The returned pairs nevertheless attained 5094 to 6724 in the common evaluation (Table~\ref{tab:a-cmp-seeds}), above $R^{\ast}_1$ in every run. A low warm-up return therefore did not rule out a high return after co-optimization.

\paragraph{Scope.}
The map supports the selection by speed of \oursinit: speed was correlated with value in all three comparisons. An advantage of speed over the warm-up return was not resolved, however, and the quadrant structure was observed only in part, with no clear easy--low-value morphology. The evidence rests on one warm-up seed and 20 to 40 morphologies.

\subsection{Comparison}\label{ssec:r-comparison}

\begin{figure}[t]
\centering
\includegraphics[width=0.62\linewidth]{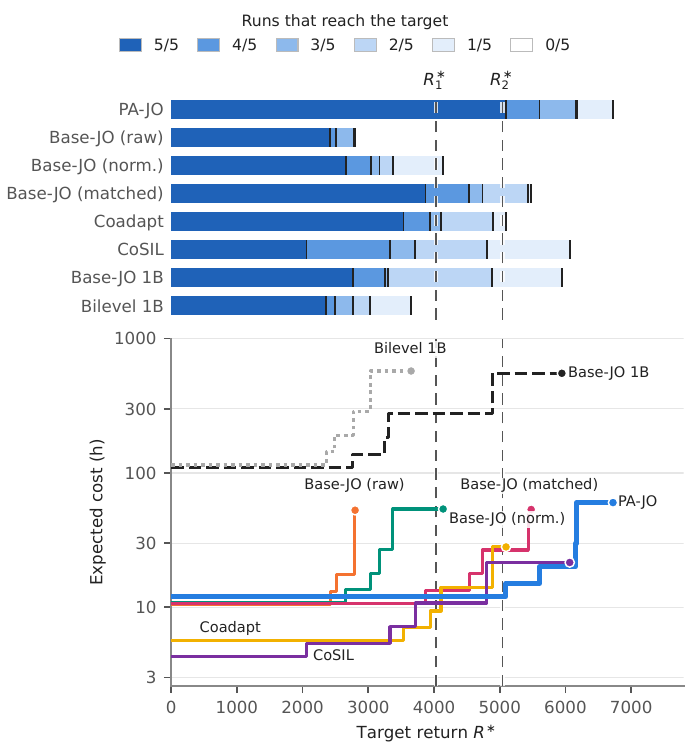}
\caption{Runs that reach a target return $R^{\ast}$ and the expected cost of reaching it, over the whole range of targets. Top: the shade gives the share $\hat{p}(R^{\ast})$ of the five runs whose return is at least $R^{\ast}$; black ticks mark the returns of the runs. Bottom: expected cost $C(R^{\ast})$ in hours on one machine; each line ends at the best run of the method. Dashed vertical lines: the targets of Table~\ref{tab:r-cmp-cost}.}
\label{fig:r-cmp-target}
\end{figure}

The comparison concerns the cost of one desired solution under each method. Table~\ref{tab:r-cmp-perf} reports the performance of the returned pairs and Table~\ref{tab:r-cmp-cost} their costs. Table~\ref{tab:r-cmp-demanding} gives the success counts and costs at five demanding targets. Because five seeds give a coarse estimate of $N$ and a small shift of the target can change the count, Fig.~\ref{fig:r-cmp-target} extends $N$ and $C$ to all targets.

\begin{table}[t]
\centering
\caption{Performance of the returned pairs in the common evaluation. Return: mean $\pm$ standard deviation over five seeds, and the lowest seed. Forward, Control, and Full: means over the seeds of the summed forward reward, the summed control cost, and the share of full-length episodes. Base-JO (matched): Base-JO (norm.) with the learning rates of \ours for the morphology distribution. $\uparrow$: higher is better; $\downarrow$: lower is better. Bold: best value in each column.}
\label{tab:r-cmp-perf}
\small
\begin{adjustbox}{max width=\linewidth}
\begin{tabular}{@{}lccccc@{}}
\toprule
Method & Return $\uparrow$ & Lowest seed $\uparrow$ & Forward $\uparrow$ & Control $\downarrow$ & Full (\%) $\uparrow$ \\
\midrule
\ours & {\boldmath$5950\pm621$} & \textbf{5094} & \textbf{5354} & \textbf{2.41} & 98 \\
Base-JO (raw), 100M steps & $2660\pm179$ & 2422 & 2064 & 2.84 & 98 \\
Base-JO (norm.), 100M steps & $3274\pm550$ & 2655 & 2679 & 3.10 & 98 \\
Base-JO (matched), 100M steps & $4812\pm671$ & 3870 & 4216 & 2.98 & \textbf{99} \\
Coadapt & $4315\pm659$ & 3535 & 3754 & 2.43 & 76 \\
CoSIL & $3994\pm1516$ & 2059 & 3417 & 2.71 & 81 \\
Base-JO 1B & $4030\pm1337$ & 2764 & 3473 & 3.14 & 82 \\
Bilevel 1B & $2859\pm513$ & 2360 & 2284 & 2.43 & 93 \\
\bottomrule
\end{tabular}
\end{adjustbox}
\end{table}

\begin{table}[t]
\centering
\caption{Cost of a desired solution. Steps in 1M environment steps, time in hours converted to one machine (Appendix~\ref{app:comparison}). Runs: number of the five runs whose return reaches the target; $N$: expected number of runs until one does; $C$: cost of one run times $N$. $R^{\ast}_1=4030$: mean return of Base-JO 1B. $R^{\ast}_2=5043$: 75\% of the best-known return $R_{\max}=6724$. --: no estimate, because none of the five runs reached the target. $^{\dagger}$SAC is used with GPU.}
\label{tab:r-cmp-cost}
\small
\setlength{\tabcolsep}{3.5pt}
\begin{adjustbox}{max width=\linewidth}
\begin{tabular}{@{}lrrccrrccrr@{}}
\toprule
 & \multicolumn{2}{c}{One run} & \multicolumn{4}{c}{Target $R^{\ast}_1$} & \multicolumn{4}{c}{Target $R^{\ast}_2$} \\
\cmidrule(lr){2-3}\cmidrule(lr){4-7}\cmidrule(l){8-11}
Method & Steps & Time & Runs & $N$ & $C$ (steps) & $C$ (h) & Runs & $N$ & $C$ (steps) & $C$ (h) \\
\midrule
\ours & 117 & 12.0 & 5/5 & 1.00 & 117 & 12.0 & 5/5 & 1.00 & 117 & 12.0 \\
Base-JO (raw), 100M steps & 100 & 10.6 & 0/5 & -- & -- & -- & 0/5 & -- & -- & -- \\
Base-JO (norm.), 100M steps & 100 & 10.8 & 1/5 & 5.00 & 500 & 53.9 & 0/5 & -- & -- & -- \\
Base-JO (matched), 100M steps & 100 & 10.7 & 4/5 & 1.25 & 125 & 13.4 & 2/5 & 2.50 & 250 & 26.7 \\
Coadapt$^{\dagger}$ & 3.8 & 5.6 & 3/5 & 1.67 & 6.3 & 9.4 & 1/5 & 5.00 & 18.8 & 28.1 \\
CoSIL$^{\dagger}$ & 2.8 & 4.3 & 2/5 & 2.50 & 7.0 & 10.8 & 1/5 & 5.00 & 14.1 & 21.6 \\
Base-JO 1B & 1000 & 110.2 & 2/5 & 2.50 & 2500 & 275.6 & 1/5 & 5.00 & 5000 & 551.2 \\
Bilevel 1B & 1002 & 114.6 & 0/5 & -- & -- & -- & 0/5 & -- & -- & -- \\
\bottomrule
\end{tabular}
\end{adjustbox}
\end{table}

\begin{table}[t]
\centering
\caption{Success counts and expected costs at demanding targets, set at fractions of the best-known return $R_{\max}=6724$. Each entry gives the number of the five runs that reach the target, the expected cost in hours on one machine, and the expected cost in 1M environment steps. Base-JO (raw), Base-JO (norm.), and Bilevel 1B reached none of these targets and are omitted. --: no estimate, because no run reached the target. $^{\dagger}$SAC is used with GPU.}
\label{tab:r-cmp-demanding}
\small
\setlength{\tabcolsep}{3.5pt}
\newcommand{\ent}[3]{#1\,$\cdot$\,#2\,$\cdot$\,#3}
\begin{adjustbox}{max width=\linewidth}
\begin{tabular}{@{}lccccc@{}}
\toprule
Target & \ours & Base-JO (matched) & Coadapt$^{\dagger}$ & CoSIL$^{\dagger}$ & Base-JO 1B \\
\midrule
70\% (4706) & \ent{5/5}{12.0}{117} & \ent{3/5}{17.8}{167} & \ent{2/5}{14.1}{9.4}  & \ent{2/5}{10.8}{7.0}  & \ent{2/5}{275.6}{2500} \\
75\% (5043) & \ent{5/5}{12.0}{117} & \ent{2/5}{26.7}{250} & \ent{1/5}{28.1}{18.8} & \ent{1/5}{21.6}{14.1} & \ent{1/5}{551.2}{5000} \\
80\% (5379) & \ent{4/5}{15.0}{146} & \ent{2/5}{26.7}{250} & \ent{0/5}{--}{--}     & \ent{1/5}{21.6}{14.1} & \ent{1/5}{551.2}{5000} \\
85\% (5715) & \ent{3/5}{20.1}{195} & \ent{0/5}{--}{--}    & \ent{0/5}{--}{--}     & \ent{1/5}{21.6}{14.1} & \ent{1/5}{551.2}{5000} \\
90\% (6051) & \ent{3/5}{20.1}{195} & \ent{0/5}{--}{--}    & \ent{0/5}{--}{--}     & \ent{1/5}{21.6}{14.1} & \ent{0/5}{--}{--} \\
\bottomrule
\end{tabular}
\end{adjustbox}
\end{table}

\paragraph{Cost.}
At $R^{\ast}_1$, a desired solution cost an estimated $1.17\times10^{8}$ steps with \ours and $2.5\times10^{9}$ steps with Base-JO 1B, a ratio of 21 in steps and 23 in time. All five runs of \ours exceeded this target, against two runs of Base-JO 1B, four of Base-JO (matched), and at most three of any other baseline. Coadapt and CoSIL were nevertheless cheaper than \ours at this target, in steps and in time.

\paragraph{Demanding targets.}
At $R^{\ast}_2$, all five runs of \ours succeeded again, against two runs of Base-JO (matched) and at most one of any other method. The estimated cost of \ours thus remained $1.17\times10^{8}$ steps and 12.0~h, whereas the cost of every other method that reached this target was at least twice that method's cost at $R^{\ast}_1$, because fewer of its runs succeeded. The ratio to Base-JO 1B rose to 43 in steps, with a lower 95\% bound of 12.

This outcome does not depend on the level of 75\% (Table~\ref{tab:r-cmp-demanding}). \ours had the highest success count at every level from 70\% to 90\% of the best-known return $R_{\max}$. Its count fell to four at 80\% and to three at 85\% and 90\%, because its lowest run reached 75.8\% of $R_{\max}$ and its second lowest 83.4\%. Among the fifteen runs of Base-JO with 100M steps, none exceeded 5478, which is 81\% of $R_{\max}$. At 85\% and above, the only successes outside \ours were single runs: one of CoSIL (6065) and, at 85\%, one of Base-JO 1B (5945).

Which method was cheapest at these targets depended on the unit of cost. In wall-clock time, \ours was the cheapest at every level from 75\% upward, at 12.0~h, 15.0~h, and 20.1~h, against 21.6~h for CoSIL at each of these levels; at 70\%, CoSIL was cheaper, at 10.8~h. In environment steps, the accelerated bilevel methods were cheaper at every level that they reached: at $R^{\ast}_2$, CoSIL required an estimated $1.41\times10^{7}$ steps and Coadapt $1.88\times10^{7}$, against $1.17\times10^{8}$ for \ours. The two units differ because SAC performs more than one gradient update per environment step (Appendix~\ref{app:comparison}): a step of Coadapt or CoSIL took about 15 times the wall-clock time of a step of \ours. These times use the estimates that favor the accelerated bilevel methods; under the update-scaled estimates of Appendix~\ref{app:comparison}, \ours is the cheapest in time at all five levels.

At demanding targets, the advantage of \ours therefore lies in the share of runs that succeed and not in the cost of one run. A run of CoSIL cost about a third of a run of \ours in time, but only one in five reached $R^{\ast}_2$. The estimates for the accelerated bilevel methods at these levels also rest on single runs: one success in five leaves a 95\% interval of $[1.4, 198]$ for $N$, against $[1.0, 2.1]$ for five in five. The comparison with Base-JO (matched), which separates the prescriptions from the input form and the learning rates, is taken up below.

\paragraph{Range of targets.}
Over the whole range of targets (Fig.~\ref{fig:r-cmp-target}), all five runs of \ours succeeded at every target up to 5094, whereas no other method succeeded in all its runs at any target above 3870. At every target that Base-JO 1B reached, its estimated cost in time was more than nine times that of \ours. Among all methods, \ours had the lowest cost in time at every target above 4800; at every lower target, at least one other method was cheaper.

\paragraph{Return.}
The mean return of \ours exceeded that of every other method, by 1138 to 3289, and all seven 95\% bootstrap intervals of the difference excluded zero (Table~\ref{tab:a-cmp-seeds}). Its lowest run (5094) was above the mean return of every other method and above all fifteen runs of Base-JO (raw), Base-JO (norm.), and Bilevel 1B, which reached at most 4139. After the Holm correction over the seven comparisons, Welch's tests gave $p\le0.015$ against Base-JO (raw), Base-JO (norm.), Bilevel 1B, and Coadapt; the differences from CoSIL, Base-JO 1B, and Base-JO (matched) were not significant at the 5\% level ($p=0.072$). 

The expected number of runs fell with a higher mean return and, relative to Base-JO 1B, a smaller spread over seeds. The standard deviation of \ours was 621, against 1337 for Base-JO 1B and 1516 for CoSIL; it was close to those of Base-JO (norm.), Base-JO (matched), and Coadapt (550--671), whose mean returns were lower by 1138 to 2676. Relative to the mean, the spread of \ours (10\%) was the smallest of all methods except Base-JO (raw), whose runs converged to the same poor solution (Appendix~\ref{app:comparison}). Five seeds estimate a standard deviation only coarsely, so the contributions of the mean and of the spread were not separated.

The gain over the baselines came from speed: \ours had the highest summed forward reward and the lowest control cost, and 98\% of its episodes reached the full length (Table~\ref{tab:r-cmp-perf}).

\paragraph{Input normalization as a source of the gain.}
Input normalization, the first prescription, does not account for the gain. Base-JO (norm.) differs from Base-JO (raw) only in this prescription, and its mean return was higher by 614, which was not significant at the 5\% level ($p=0.065$, uncorrected Welch test); \ours still exceeded Base-JO (norm.) by 2676. The difference was as large with raw input on both sides: the three runs of \ours without input normalization exceeded Base-JO (raw) by 2536 ($p<0.001$), and the lowest of them (5049) exceeded the best run of Base-JO (raw) (2799).

\paragraph{Learning rates and input normalization.}
More than half of the gain over Base-JO (norm.) is obtained without the prescriptions, by larger learning rates of the morphology distribution applied on top of input normalization. For the log standard deviations, \ours uses 20 times the learning rate of Base-JO (Section~\ref{ssec:s-protocol}). With its own learning rate, the standard deviations of Base-JO 100M had fallen only to 0.76--0.82 of their initial values by the start of fine-tuning, against 0.08--0.13 at the end of a run of \ours. Base-JO (matched) removes this difference: its standard deviations fell to 0.09--0.13, and its mean return rose from 3274 to 4812 ($p=0.005$), which is 57\% of the difference between Base-JO (norm.) and \ours. Its learning rates were taken from \ours without further tuning.

This share is conditional on input normalization, which Base-JO (matched) retains. A morphology distribution that moves faster requires a policy that follows it, and a policy with raw input hardly distinguishes morphologies (Section~\ref{ssec:r-input}). The available comparisons are consistent with this dependence. At the learning rate of Base-JO, under which the components hardly narrowed, input normalization raised the mean return by 614 ($p=0.065$); at the learning rates of \ours, removing it from \ours lowered the return in every seed, by 1146 on average (Section~\ref{ssec:r-ablation}). The loss was thus larger where the distribution moved faster, although the two comparisons differ in method as well as in learning rate.

The reduction of cost at the level of $R^{\ast}_1$ relative to the original budget is therefore attributable to input normalization together with these learning rates and does not require the other prescriptions. Four of the five runs of Base-JO (matched) exceeded $R^{\ast}_1$, for an estimated cost of $1.25\times10^{8}$ steps, close to the $1.17\times10^{8}$ of \ours and one twentieth of that of Base-JO 1B; with its own learning rates, input normalization alone gave one success in five runs. Within \ours, reaching $R^{\ast}_1$ did not depend on any single prescription either: all 15 runs of the ablation (Section~\ref{ssec:r-ablation}), each with one prescription undone, exceeded this target, the lowest at 4359.

\paragraph{Remaining difference.}
The difference that remains after the learning rates are matched is associated with the prescriptions and with the number of components, which also differs. \ours exceeded Base-JO (matched) in every seed, by 1138 on average (95\% bootstrap interval 427 to 1855; Welch $p=0.024$ uncorrected, $p=0.072$ corrected). At $R^{\ast}_2$, five runs of \ours and two of Base-JO (matched) succeeded, for estimated costs of $1.17\times10^{8}$ and $2.5\times10^{8}$ steps; with five runs per method, the interval of this cost ratio includes one (Appendix~\ref{app:comparison}). Clipping is one of the design choices that still differ: at the start of fine-tuning, the component mean of Base-JO (matched) lay outside the box in four to six of the eight parameters, against six to eight for Base-JO with its own learning rate.

\subsection{Ablation}\label{ssec:r-ablation}

\begin{figure}[t]
\centering
\includegraphics[width=\linewidth]{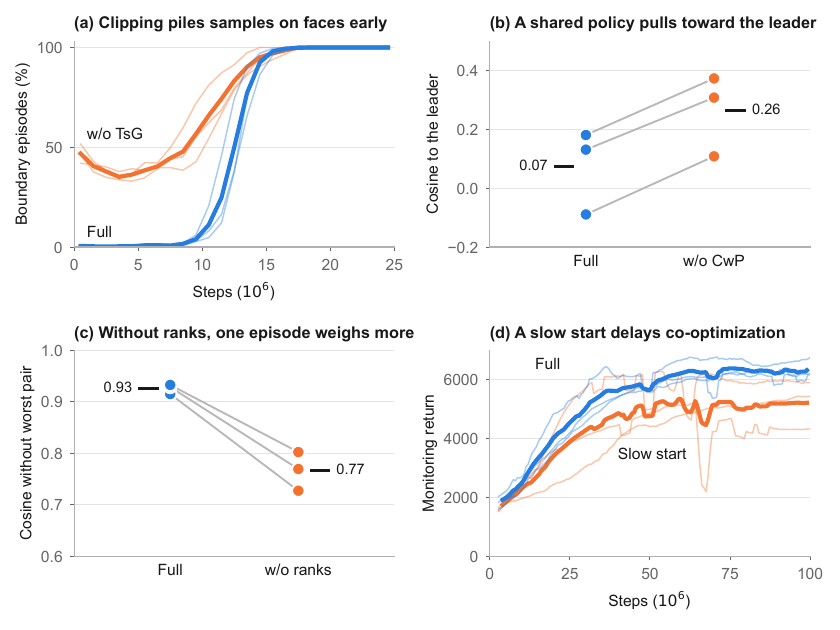}
\caption{Signatures of the distortions with and without one prescription, three seeds each. Blue: \ours (Full). Orange: the variant without the prescription; the slow start is w/o \oursinit. In (a) and (d), thin lines are seeds and thick lines their mean. In (b) and (c), gray lines connect runs with the same seed and black bars mark the means. (a) Share of episodes whose morphology has at least one of its eight parameters within 2\% of the interval width of its lower or upper bound, over the first $2.5\times10^{7}$ steps. A share of 100\% does not mean that all parameters lie at a bound. (b) Mean cosine between the step of a component mean and the direction to the leading component, the one with the highest mean training return before the first removal. (c) Mean cosine between the gradient estimate for the mean and the same estimate without the pair that contains the episode of lowest return; the axis starts at $0.6$. (d) Monitoring return, running mean of five.}
\label{fig:r-abl-distortion}
\end{figure}

The comparison evaluates \ours as a whole and does not show whether each prescription acts on the distortion that it targets. The ablation therefore removes one prescription at a time, with all other settings unchanged (Table~\ref{tab:r-abl-variants}). Four variants revert to the design of Base-JO; the fifth starts from slower morphologies. Each variant was run with seeds 42, 43, and 44 and is compared with the run of \ours of the same seed. For input normalization, the final return is compared; for every other prescription, a signature of the targeted distortion is measured (Fig.~\ref{fig:r-abl-distortion}). The $p$-values are from uncorrected paired $t$-tests over the three seeds and are indicative only.

\begin{table}[t]
\centering
\caption{Ablation variants. Each variant changes one prescription of \ours.}
\label{tab:r-abl-variants}
\small
\begin{tabular}{@{}>{\raggedright\arraybackslash}p{0.22\linewidth}>{\raggedright\arraybackslash}p{0.73\linewidth}@{}}
\toprule
Variant & Change \\
\midrule
w/o input normalization & Physical morphology parameters and unnormalized states as policy input, as in Base-JO \\
w/o TsG & Gaussian components whose samples are clipped to the box; the score is evaluated at the unclipped sample, as in Base-JO \\
w/o CwP & One policy shared by all components, as in Base-JO; slow weight reallocation and removal are kept \\
w/o rank-based update & Independent samples and standardized returns \eqref{eq:pf-ejo-update}, as in Base-JO, in place of mirrored pairs and centered ranks \\
w/o \oursinit & Components fitted to the slower 70\% of the warm-up evaluation, the complement of the set that \oursinit uses \\
\bottomrule
\end{tabular}
\end{table}

\paragraph{Input normalization.}
Without input normalization, the final return fell in every seed, by 1146 on average ($p=0.056$). A policy with raw input hardly distinguishes morphologies (Section~\ref{ssec:r-input}) and therefore cannot adapt to them individually, as the other prescriptions require.

\paragraph{TsG.}
Clipping concentrated samples at the boundary early. In the first $5\times10^{6}$ steps, 38\% to 41\% of the episodes of w/o TsG had a coordinate within $0.02$ of the interval width from a face, against less than 1\% for \ours ($p=0.001$).

The boundary itself is not harmful; reaching it early is. With the TsG, the share of such episodes also rose to about 100\%, but only after $1.6\times10^{7}$ to $1.8\times10^{7}$ steps. A mean that reaches a face early leaves the interior before the policy has adapted, and the remaining parameters are then optimized around the parameter that has converged. Without the TsG, three coordinates of the mean of the remaining component reached a face after $1.1\times10^{7}$ to $1.7\times10^{7}$ steps, against $2.1\times10^{7}$ to $6.9\times10^{7}$ steps with it; this difference was not significant ($p=0.12$).

\paragraph{CwP.}
A shared policy drew the other components toward the leading component, the one of highest mean training return before the first removal. The cosine between the steps of the other component means and the direction to the leading mean was $0.11$, $0.37$, and $0.31$ without CwP, against $-0.09$, $0.18$, and $0.13$ with it ($p=0.001$).

Such a pull is expected to narrow the search: the components are meant to explore different regions, but under a shared policy they follow the region to which the policy adapted first, whatever its value. Consistently, the other components moved away from the leading component less: before the first removal, their distance from it grew by 5\% to 16\% without CwP and by 31\% to 47\% with it ($p=0.012$, Table~\ref{tab:a-abl-mech}).

\begin{table}[t]
\centering
\caption{Measurements of the targeted distortions per seed; the measurement for the input normalization is in Table~\ref{tab:r-input}. Rows marked $\ast$ are those of Section~\ref{ssec:r-ablation}. Steps in 1M; --: not reached or not tested. $p$: paired $t$-test over three seeds (two-sided, uncorrected).}
\label{tab:a-abl-mech}
\small
\setlength{\tabcolsep}{4pt}
\begin{adjustbox}{max width=\linewidth}
\begin{tabular}{@{}>{\raggedright\arraybackslash}p{0.43\linewidth}rrrrrrr@{}}
\toprule
 & \multicolumn{3}{c}{\ours} & \multicolumn{3}{c}{Variant} & \\
\cmidrule(lr){2-4}\cmidrule(lr){5-7}
Measure & 42 & 43 & 44 & 42 & 43 & 44 & $p$ \\
\midrule
$\ast$ Episodes within $0.02$ of a face, first $5\times10^{6}$ steps (\%) & 0.4 & 0.6 & 0.2 & 41.1 & 37.6 & 40.2 & 0.001 \\
Episodes clipped onto a face, first $5\times10^{6}$ steps (\%) & 0.0 & 0.0 & 0.0 & 34.6 & 31.8 & 34.4 & 0.001 \\
$\ast$ First step with three coordinates of the mean at a face & 21.1 & 46.4 & 69.2 & 11.4 & 13.4 & 17.3 & 0.123 \\
$\ast$ Cosine between steps and direction to the leading mean & $-0.089$ & 0.182 & 0.132 & 0.109 & 0.374 & 0.309 & 0.001 \\
Correlation of return with nearness to the leading mean & 0.104 & 0.216 & 0.158 & 0.162 & 0.291 & 0.254 & 0.020 \\
Distance to the leading mean, first removal relative to start & 1.47 & 1.31 & 1.42 & 1.11 & 1.05 & 1.16 & 0.012 \\
$\ast$ Cosine of the mean update without the worst pair & 0.915 & 0.929 & 0.933 & 0.727 & 0.769 & 0.802 & 0.011 \\
Cases with this cosine below $0.5$ (\%) & 1.7 & 1.6 & 0.7 & 15.5 & 11.6 & 7.6 & 0.035 \\
$\ast$ Cases with a reversed sign (\%) & 0.1 & 0.2 & 0.1 & 3.2 & 2.4 & 1.0 & 0.083 \\
$\ast$ Warm-up speed percentile of the initial components & 76 & 71 & 80 & 40 & 39 & 47 & -- \\
$\ast$ Monitoring return, mean over the run & 5068 & 5080 & 5721 & 4005 & 4003 & 5188 & 0.038 \\
\bottomrule
\end{tabular}
\end{adjustbox}
\end{table}

\paragraph{Rank-based update.}
Without ranks, a single episode had more influence on the update of the mean. At each iteration, the gradient estimate was recomputed without the pair that contains the episode of lowest return; in w/o rank-based update, a pair is two independent samples run in place of a mirrored pair. A cosine near one between the two estimates means that the pair hardly affected the direction of the update. The mean cosine was $0.73$ to $0.80$ without ranks and $0.92$ to $0.93$ with them ($p=0.011$), and the direction reversed in 1.0\% to 3.2\% of the cases without ranks and in at most 0.2\% with them ($p=0.083$).

This influence is harmful when a low return does not reflect a low value. A return can also be low because the policy has not yet adapted to the morphology or because of episode noise, and the update then follows the gap or the noise. The test does not identify the cause of a low return; it shows that ranks limit its influence in either case. Standardized returns on the mirrored samples of \ours also gave a lower cosine than ranks in every seed ($p=0.018$), so the effect is attributable to the ranks and not to the mirroring.

\paragraph{\oursinit.}
A start from slower morphologies slowed co-optimization. The initial components of w/o \oursinit lay at the 39th to 47th percentile of warm-up speed, against the 71st to 80th for \ours. The monitoring return averaged over the run was lower in every seed, by 891 on average ($p=0.038$), and its running mean reached 5500 within $4.2\times10^{7}$ steps in all three runs of \ours but in only one run of the variant.

The slow start did not confine the search to slow morphologies, but it led to different solutions. The 50 evaluated morphologies closest to the returned morphology lay, on average, at the 77th to 86th percentile of warm-up speed, against the 94th, 53rd, and 63rd for \ours. The returned morphologies nevertheless differed from those of \ours of the same seed by about as much as those of \ours differed across seeds. \oursinit thus provides a favorable starting point but does not indicate the region of the final solution.

\paragraph{Scope and limits.}
The ablation measures signatures of the distortions, not the surrogate gap itself. The gap of a morphology requires its value $F(m)$, whose estimation would need a separately trained policy for every sampled morphology, at the cost that joint methods avoid, and would still give only a lower bound. The signatures therefore do not quantify the cost of each distortion.

\section{Conclusion}
This study compared DRL-based co-design methods by the cost of a desired solution, the budget of one run multiplied by the expected number of runs, and examined both factors for Base-JO in Walker2d. The comparison included a basic bilevel method and two accelerated bilevel methods, Coadapt and the recent CoSIL. Costs were evaluated at a reference target, the mean return of Base-JO with 1B steps, and at demanding targets set at fractions of the best-known return.

The large budget of Base-JO was traced to its policy input and to the learning rates of its morphology distribution. A policy that received the morphology in physical units made little use of it. With input normalization and larger learning rates, four of five runs of Base-JO with 100M steps exceeded the reference target, at one twentieth of the estimated cost. This gain was obtained on top of input normalization, and the shares of the two changes were not separated; within \ours, removing input normalization lowered the return in every seed, by 1146 on average.

Because co-design seeks the best solution, the demanding targets are the main criterion. All five runs of \ours reached 75\% of the best-known return, which at most two of five runs of any other method reached; \ours had the highest success count at every level from 70\% to 90\%, and only its runs exceeded 6065. The expected number of runs fell with a higher mean return and with a spread over seeds less than half that of Base-JO with 1B steps; with five seeds, the two contributions were not separated. Which method was cheapest depended on the target and on the unit of cost. In wall-clock time, \ours was the cheapest at every level from 75\% upward, and accelerated bilevel methods were cheaper at lower targets. In environment steps, accelerated bilevel methods were cheaper at every target that they reached, although only one of their five runs reached 75\%.  Against Base-JO with the same input and learning rates, \ours returned more in every seed: no run of the former exceeded 5478, whereas three runs of \ours exceeded 6065. With five runs per method, however, this advantage was not statistically established: the difference in mean return was not significant after correction for multiple comparisons ($p=0.072$), and the interval of the cost ratio at 75\% of the best-known return included one.

The warm-up return ranked morphologies primarily by survival. The value of a morphology was correlated with its forward speed, whereas no correlation with the warm-up return was resolved. The two morphologies of highest value were ones on which the warm-up policy fell, and in all five runs the morphology that \ours returned lay in the lower half of the warm-up return. In the ablation, removing a prescription brought back the signature of the distortion that it targets. These signatures are consistent with each prescription acting on its target, and no single prescription was necessary to reach the reference target.

The surrogate gap itself was not measured, because the value of every sampled morphology would cost as much as a bilevel method. The prescriptions reduce its non-uniformity without removing it, and neither the cost of each distortion nor the non-uniformity that remains was quantified. The best-known return is a lower bound on the optimum and was attained by a run of \ours, and the wall-clock times of the accelerated bilevel methods are estimates. The results rest on one planar locomotion task in simulation and on five seeds per method, so further tasks and seeds are needed to establish how far they carry over.

\section*{Acknowledgments}
This work was supported by the National Research Foundation of Korea (NRF) grant funded by the Korea government (Ministry of Science and ICT, MSIT) [grant number 2023R1A2C1006655]; and the Chung-Ang University Graduate Research Scholarship. The funding sources had no involvement in the study design; in the collection, analysis, and interpretation of data; in the writing of the report; or in the decision to submit the article for publication.

\paragraph{Data availability.}
The code and data used in this study are available from the corresponding author upon reasonable request.

\paragraph{Use of generative AI.}
During the preparation of this manuscript, the authors used Claude (Anthropic) to improve the organization, clarity, and language of text that they had written. The research questions, the method, the experiments, the analyses, and the conclusions are the authors' own. The authors reviewed and edited all content and take full responsibility for the article.

\bibliographystyle{plainnat}
\bibliography{refs}

\appendix
\section{Additional comparison results}\label{app:comparison}

This appendix gives further settings of the baselines, the returns of all runs, intervals of the cost, the spread of the returned pairs, the standard deviations of the morphology distributions, and the conversion of wall-clock times to one machine.

\paragraph{Further settings and returned pairs of the baselines.}
The CMA-ES of Bilevel 1B uses eight candidates per generation, an initial mean at the center of $\mathcal{M}$, and an initial step size of $0.4$ times the mean width of the parameter intervals. Coadapt and CoSIL maximize the population critic by particle swarm optimization with 700 particles and 250 iterations, and fix the entropy coefficient of SAC at $0.01$, which performed better than automatic tuning in preliminary runs. Their returned morphology is selected with the reset seeds 10000--10004.

For Base-JO with 100M steps, checkpoints are saved every 1M steps, and the returned pair is the policy of the last checkpoint with the clipped mean of the surviving component, at which the morphology is fixed during fine-tuning.

\paragraph{Returns per seed.}
Table~\ref{tab:a-cmp-seeds} reports the return of every returned pair and the comparison with \ours. The intervals are percentile bootstrap intervals of the difference between two means, with the runs of each method resampled independently. Because such intervals tend to be narrow with five runs, Welch's tests are reported as well.

\begin{table}[t]
\centering
\caption{Return of the returned pair per seed in the common evaluation. Diff.: mean return of \ours minus that of the method, with its 95\% bootstrap interval. $p$: Welch $t$-test; $p_{\mathrm{H}}$: after the Holm correction for the seven comparisons. Base-JO (matched): see Section~\ref{ssec:s-baselines}.}
\label{tab:a-cmp-seeds}
\small
\setlength{\tabcolsep}{3pt}
\begin{adjustbox}{max width=\linewidth}
\begin{tabular}{@{}lrrrrrrcrr@{}}
\toprule
Method & 41 & 42 & 43 & 44 & 45 & Diff. & 95\% interval & $p$ & $p_{\mathrm{H}}$ \\
\midrule
\ours & 5094.2 & 6173.6 & 6152.7 & 6723.5 & 5605.6 & -- & -- & -- & -- \\
Base-JO (raw), 100M steps & 2512.1 & 2783.3 & 2422.4 & 2798.8 & 2785.9 & $+3289$ & $[2779,\,3782]$ & $<0.001$ & $<0.001$ \\
Base-JO (norm.), 100M steps & 3169.9 & 3034.6 & 4138.6 & 2654.9 & 3372.6 & $+2676$ & $[2008,\,3302]$ & $<0.001$ & $<0.001$ \\
Base-JO (matched), 100M steps & 4737.9 & 3870.3 & 4538.1 & 5435.3 & 5478.3 & $+1138$ & $[427,\,1855]$ & 0.024 & 0.072 \\
Coadapt & 4106.5 & 3535.1 & 4895.1 & 3944.4 & 5095.9 & $+1635$ & $[916,\,2332]$ & 0.004 & 0.015 \\
CoSIL & 3330.4 & 4799.5 & 2059.4 & 6064.9 & 3714.8 & $+1956$ & $[675,\,3202]$ & 0.042 & 0.072 \\
Base-JO 1B & 2764.4 & 3302.8 & 4888.0 & 3247.9 & 5945.3 & $+1920$ & $[738,\,2996]$ & 0.029 & 0.072 \\
Bilevel 1B & 2768.1 & 3651.1 & 2487.8 & 3030.2 & 2359.7 & $+3091$ & $[2444,\,3701]$ & $<0.001$ & $<0.001$ \\
\bottomrule
\end{tabular}
\end{adjustbox}
\end{table}

\paragraph{Intervals of the cost.}
The expected number of runs has a wide interval, whereas the cost ratio to Base-JO 1B remains well above one. The 95\% Clopper--Pearson interval of the success probability gives an interval for $N$ of $[1.0,2.1]$ for five successes in five runs, $[1.0,3.5]$ for four, $[1.1,6.8]$ for three, $[1.2,19]$ for two, and $[1.4,198]$ for one; with no success, $N$ is bounded only from below, at 1.9.

For the ratio of the expected cost of Base-JO 1B to that of \ours, the two success probabilities receive independent posteriors under the Jeffreys prior, with the cost per run and the target $R^{\ast}_1$ fixed. The 95\% interval in steps is $[9.2,83]$ around the estimate of 21; when the runs are resampled instead and $R^{\ast}_1$ is recomputed from the resampled runs of Base-JO 1B, it is $[11,43]$. For Base-JO (matched), the ratio of its expected cost in steps to that of \ours is 1.07 at $R^{\ast}_1$ and 2.13 at $R^{\ast}_2$, with intervals under the Jeffreys prior of $[0.65,2.1]$ and $[0.92,8.3]$, both of which include one.

\paragraph{Spread of the returned pairs.}
The spread of the returned morphologies and behaviors measures how similar the solutions of different seeds are. For the morphology, each returned parameter is normalized by its default value, $\varsigma_{i,j}=m_{i,j}/m^{\mathrm{def}}_{j}$ for seed $i$ and parameter $j$, and the spread is the root mean square over parameters of the standard deviation over seeds, in percent of the default values,
\begin{equation}
\mathrm{SD}_{m}=\Bigl(\frac{1}{d_m}\sum_{j=1}^{d_m}\bigl[100\cdot\operatorname{sd}_{i}(\varsigma_{i,j})\bigr]^{2}\Bigr)^{1/2}.
\label{eq:s-shape}
\end{equation}
For the behavior, the states of the first ten evaluation episodes of run $i$, without the horizontal position, form a sample $\mathcal{X}_i$, and all samples are standardized by one normalizer. The distance between two samples is the square root of the biased estimate of the maximum mean discrepancy (MMD)~\citep{gretton2012kernel} with a Gaussian kernel, computed from 1000 states per sample with one bandwidth chosen by the median heuristic. The distance between the even- and odd-numbered episodes of the same run is subtracted to account for evaluation noise,
\begin{equation}
D_{b}=\binom{S}{2}^{-1}\sum_{i<i'}\mathrm{MMD}\bigl(\mathcal{X}_i,\mathcal{X}_{i'}\bigr)-\frac{1}{S}\sum_{i=1}^{S}\mathrm{MMD}\bigl(\mathcal{X}_i^{\mathrm{even}},\mathcal{X}_i^{\mathrm{odd}}\bigr).
\label{eq:s-mmd}
\end{equation}

\begin{table}[t]
\centering
\caption{Spread of the returned pairs over five seeds, with the mean return for reference. $\mathrm{SD}_m$: morphology spread \eqref{eq:s-shape}, in percent of the default dimensions. $D_b$: behavior spread \eqref{eq:s-mmd}. $\uparrow$: higher is better. $\downarrow$: lower means more similar solutions across seeds, which is desirable only at a comparable return.}
\label{tab:a-cmp-spread}
\small
\begin{adjustbox}{max width=\linewidth}
\begin{tabular}{@{}lccc@{}}
\toprule
Method & Return $\uparrow$ & $\mathrm{SD}_m$ (\%) $\downarrow$ & $D_b$ $\downarrow$ \\
\midrule
\ours & 5950 & 32.3 & 0.37 \\
Base-JO (raw), 100M steps & 2660 & 29.3 & 0.24 \\
Base-JO (norm.), 100M steps & 3274 & 48.5 & 0.16 \\
Base-JO (matched), 100M steps & 4812 & 45.2 & 0.24 \\
Coadapt & 4315 & 55.7 & 0.39 \\
CoSIL & 3994 & 54.7 & 0.43 \\
Base-JO 1B & 4030 & 49.7 & 0.55 \\
Bilevel 1B & 2859 & 49.7 & 0.45 \\
\bottomrule
\end{tabular}
\end{adjustbox}
\end{table}

The spread must be read together with the return and does not rank the methods (Table~\ref{tab:a-cmp-spread}). Runs can converge to the same poor solution: Base-JO (raw) had the smallest morphology spread and the lowest mean return, because six of its eight parameters reached the same bound of $\mathcal{M}$ in every run. A large spread among mediocre solutions is equally uninformative, since a run whose return is too low is repeated whatever its morphology. \ours did not return a common solution; its morphology spread was the second smallest and its behavior spread the fourth smallest among the eight methods. Base-JO (matched), the baseline of highest return, had a larger morphology spread but a smaller behavior spread; its runs thus exceeded $R^{\ast}_1$ with different bodies.

\paragraph{Standard deviations of the morphology distribution.}
At its own learning rate, Base-JO hardly narrowed its components within 100M steps. Over its ten runs, the geometric mean over the eight parameters of the standard deviation of the surviving component, relative to its initial value, was 0.95 to 0.97 at the first halving and 0.76 to 0.82 at the start of fine-tuning, after 558 to 580 updates of that component. For \ours, the same quantity in the latent coordinates was 0.08 to 0.13 at the end of the runs, after about 1510 updates.

The morphologies sampled by Base-JO nevertheless became similar, because clipping absorbed the differences. Between $8\times10^{7}$ and $9\times10^{7}$ steps, the component mean lay outside the box in six to eight of the eight parameters, 78\% to 99\% of the sampled coordinates lay exactly on a face, and the standard deviation of the samples had fallen from 27--31\% of the interval width (between $1\times10^{7}$ and $3\times10^{7}$ steps) to 1--7\%. For \ours, this standard deviation was 0.5--0.9\% in the same window.

The learning rate explains why the components of Base-JO stayed wide, but not why their means left the box. With the learning rates of \ours, the same ratio in the five runs of Base-JO (matched) was 0.46 to 0.55 at the first halving and 0.09 to 0.13 at the start of fine-tuning, so the components narrowed through their own updates. The component mean nevertheless lay outside the box in four to six of the eight parameters, 48\% to 75\% of the sampled coordinates lay on a face, and the standard deviation of the samples was 0.9--2.0\% of the interval width.

\paragraph{Wall-clock time.}
The runs were distributed over five machines, and all recorded times are converted to the time on the desktop with the Core i5-12400. The factor of a machine is the median ratio of its time per step to that of this desktop over pairs of runs with the same code and budget: $0.948$ for the laptop with the Core i5-11400H (13 pairs), $1.138$ for the laptop with the Ryzen 7 5800H (8 pairs), $1.52$ for the server with two Intel Xeon Gold 6248 processors (4 pairs), and $0.832$ for the desktop with the Core i5-14600K (9 pairs). Each recorded time is divided by the factor of its machine. For \ours, the warm-up with its evaluation and the co-optimization are converted separately when they ran on different machines.

The runs of 100M steps used the reference desktop and the laptop with the Core i5-11400H. Coadapt and CoSIL ran on the laptop with the Ryzen 7 5800H and its NVIDIA GeForce RTX 3070 Laptop GPU. The 1B runs used these machines and the two remaining ones.

Two entries are estimates. Bilevel 1B ran on the server with two candidates in parallel, so its runtime is estimated as its number of steps ($1.002\times10^{9}$) times the time per step of Base-JO 1B on the desktop. Coadapt and CoSIL ran three instances at a time, so their runtimes are estimated from the speed of short runs without other load, $1.71$ and $1.74$~h per 1M steps before conversion.

These estimates are optimistic for Coadapt and CoSIL: the short runs made 1.37 to 1.39 gradient updates per step, the full runs 1.95 to 1.97. Scaling the runtime by the number of updates gives 8.0~h (Coadapt) and 6.2~h (CoSIL) per run, and the target above which \ours is the cheaper method then falls from 4107 to 3944 against Coadapt and from 4800 to 3715 against CoSIL, a range that includes $R^{\ast}_1$. The main text uses the estimates that favor the baselines.

\section{One iteration of co-optimization}\label{app:implementation}

This appendix gives the details of co-optimization omitted from Section~\ref{sec:method}. At the start of an iteration, component $k$ receives $\lfloor16\alpha_k\rfloor$ of the 16 environments, and systematic sampling distributes the remaining environments with the fractional parts of $16\alpha_k$ as probabilities. Every environment is then reset and stays with its component for the iteration. Each component updates its policy on the steps collected in its own environments, with a fixed minibatch size, so the number of gradient steps is proportional to its share of environments; a component without an environment is not updated. The state-normalization statistics of a component are updated at every rollout step and are fixed during the PPO update. The two episodes of a mirrored pair run consecutively in the same environment, and a pair is eligible if it starts before step $4096-2H=2896$ of the iteration. The steps of all other episodes, including those truncated at the end of the iteration, whose remaining return is estimated by the value function, enter only the PPO update. A component with fewer than ten eligible episodes skips the update of its mean and standard deviation; the gradient of this update is not clipped. Every ten iterations, the median morphology of each active component is evaluated with its policy for two deterministic monitoring episodes, which count toward $C_{\max}$ and enter neither the updates nor the selection.

\section{Gradient error of direct methods}\label{app:direct}

A direct method differentiates the surrogate objective $J(\theta;m)$ with respect to $m$ (Section~\ref{ssec:pf-joint}). By the definition of the surrogate gap \eqref{eq:pf-gap}, wherever $F$ and $J$ are differentiable,
\begin{equation}
\nabla_m F(m)-\nabla_m J(\theta;m)=\nabla_m\Delta_\theta(m),
\label{eq:pf-direct-bias}
\end{equation}
so the error of the morphology gradient is the gradient of the gap at the current morphology.

\end{document}